\documentclass{article}

\usepackage{iftex}
\ifPDFTeX
\fi
\ifXeTeX
  \usepackage[OT1]{fontenc}
\fi
\usepackage{iclr2027_conference,times}

\usepackage{amsmath,amsfonts,bm}

\def\eqref#1{equation~\ref{#1}}

\def\plaineqref#1{\ref{#1}}

\def\1{\bm{1}}

\DeclareMathAlphabet{\mathsfit}{\encodingdefault}{\sfdefault}{m}{sl}
\SetMathAlphabet{\mathsfit}{bold}{\encodingdefault}{\sfdefault}{bx}{n}

\usepackage{amsmath,amssymb,amsthm,mathtools}
\usepackage{booktabs}
\usepackage{array}
\usepackage{tabularx}
\newcolumntype{Y}{>{\centering\arraybackslash}X}
\usepackage{graphicx}
\usepackage{xcolor}
\usepackage{colortbl}
\definecolor{acssprow}{HTML}{EAF5EA}
\usepackage{xspace}
\usepackage{microtype}
\usepackage{float}
\usepackage{placeins}
\usepackage{wrapfig}
\usepackage[hidelinks]{hyperref}
\usepackage{url}
\usepackage{amsmath,amssymb}
\usepackage{algorithm}
\usepackage{algpseudocode}
\usepackage{soul}
\usepackage{xcolor}

\graphicspath{{figures/}{iclr2027/figures/}}

\title{SSP: Self-Speculative Prefill}

\author{%
  Jing Zhang\textsuperscript{1}, Zuqi Zhang\textsuperscript{1},
  Yifeng Yuan\textsuperscript{2}, Wei-Han Yu\textsuperscript{1},
  Ka-Fai Un\textsuperscript{1}, Jiawei Xu\textsuperscript{1$\ast$}\\[2pt]
  \textsuperscript{1}\,University of Macau\quad
  \textsuperscript{2}\,The Hong Kong University of Science and Technology (Guangzhou)%
}

\newcommand{\framework}{\textsc{SSP}\xspace}
\newcommand{\method}{\textsc{ACSSP}\xspace}
\newcommand{\maintablefont}{\normalsize}
\newtheorem{theorem}{Theorem}
\newtheorem{proposition}[theorem]{Proposition}

\iclrfinalcopy 

\begin{document}

\maketitle
\ificlrfinal\lhead{Preprint}\fi

\begin{abstract}
Long-context inference with short outputs, common in document question answering, retrieval, and code completion, is often dominated by prefill. Existing key-value (KV) construction methods accelerate prefill by avoiding exact computation, but often make open-loop decisions without assessing whether the constructed cache entries are acceptable, creating a difficult quality-speed trade-off. This motivates identifying which draft KV entries can be safely used, rather than requiring every draft to be exact. Therefore, we introduce \textbf{\emph{Self-Speculative Prefill} (\framework)}, a framework for verification-guided cache construction with four components: construction, verification, routing, and fallback. We analyze the theoretical boundaries of KV cache construction and verification. Our realization, \textbf{\method}, constructs KV entries using low-rank residual KV maps with original model weights frozen, verifies drafts with a training-free attention-weighted verification score, uses token-level routing to select aggressive acceptance or continuation to a conservative anchor, and reuses verification-boundary states during continuation. Compared with POP, \method improves average quality on LongBench and RepoBench by up to 7.47 points, delivers up to $1.25\times$ and $1.34\times$ TTFT speedups on RULER at 32K and 128K, respectively, and reduces mean prefill matmul FLOPs by up to 20.19\% across seven downstream tasks on Llama-3.1-8B-Instruct. Code is available at \url{https://anonymous.4open.science/r/Zgrnf7sg}.
\end{abstract}

\section{Introduction}
\label{sec:introduction}

Large language models (LLMs) \citep{brown2020fewshot,grattafiori2024llama3} increasingly serve long-context workloads with short outputs, including document question answering \citep{bai2024longbench}, retrieval, and repository-level code completion \citep{liu2024repobench}. In these workloads, prefill often dominates inference cost and latency. Native prefill propagates every prompt token through every Transformer layer \citep{vaswani2017attention} to construct the layer-wise key-value (KV) cache consumed by decoding \citep{kwon2023pagedattention}. For example, MInference \citep{jiang2024minference} reports a prefill time of approximately 30 minutes for 1M tokens with Llama-3-8B-1M on a single A100 GPU. Much of the inference cost is therefore incurred before the first output token is generated.

Existing accelerations reduce this cost by avoiding parts of exact computation. Sparse attention \citep{jiang2024minference,lai2025flexprefill} evaluates fewer query-key interactions, while prompt compression \citep{jiang2024longllmlingua} and KV eviction \citep{li2024snapkv} reduce retained tokens or cache entries. KV construction methods such as POP \citep{he2026pop} and SwiftKV \citep{qiao2025swiftkv} preserve cache positions by constructing missing entries from earlier hidden states. However, these \emph{constructor-only} methods make open-loop decisions and pass constructed KV entries directly to decoding without verifying their adequacy. Construction errors can consequently affect output quality, creating a difficult quality-speed trade-off.

\begin{figure}[!t]
    \centering
    \includegraphics[width=1\linewidth]{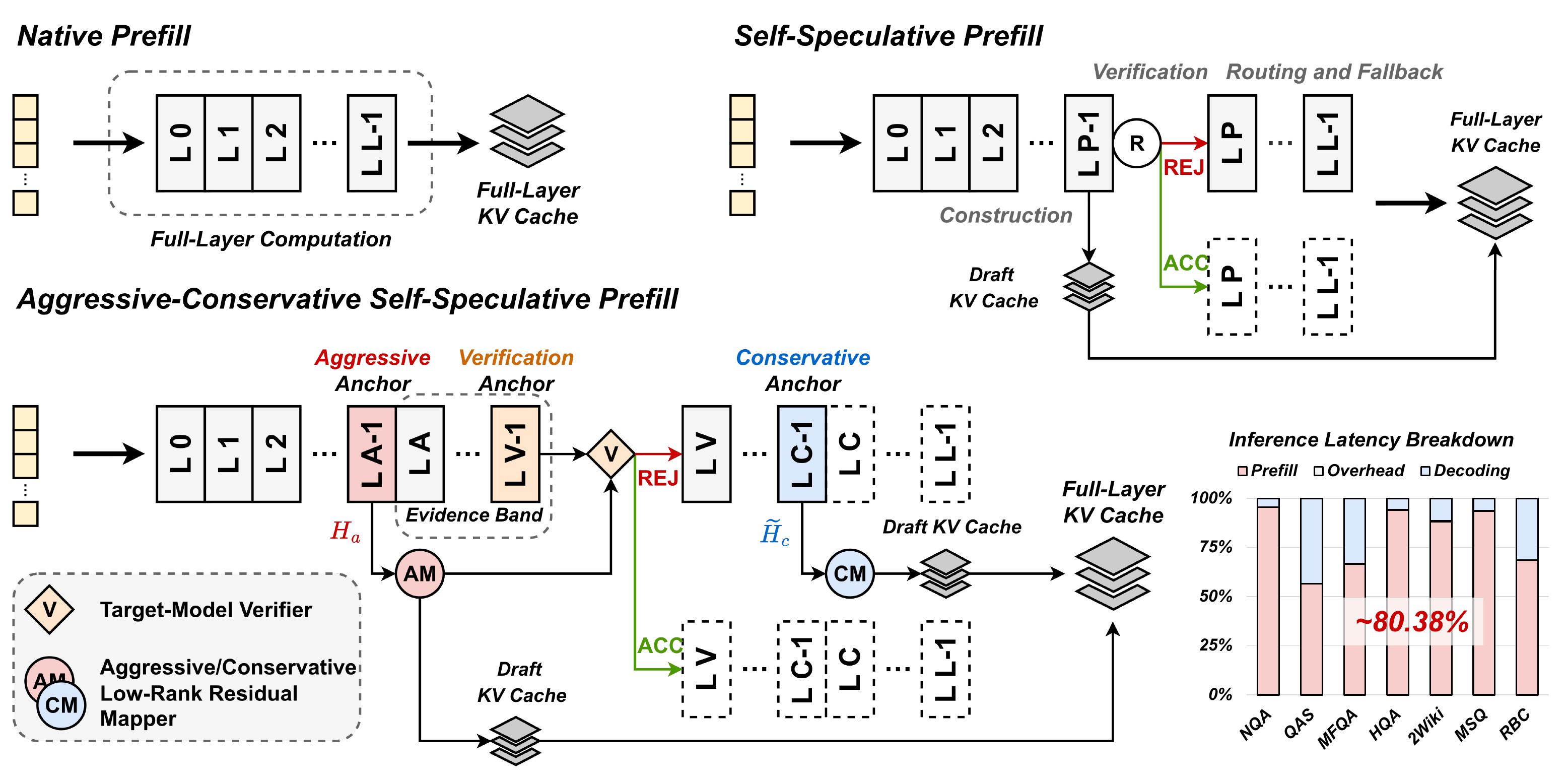}
\vspace{-11pt}
\caption{Overview of native prefill, SSP, and ACSSP. The bottom-right panel decomposes native inference latency into prefill, overhead, and decoding. Prefill accounts for approximately 80.38\% of latency in long-context and short-output workloads shown.
}
    \label{fig:ssp-overview}
\vspace{-11pt}
\end{figure}

This trade-off motivates identifying which drafts can be accepted and which require further computation. Speculative decoding \citep{leviathan2023speculative} and self-speculative decoding \citep{elhoushi2024layerskip,zhang2024draft} address a related question during generation by verifying draft tokens before accepting them. For prefill, executing the full exact suffix to verify draft KVs would eliminate the intended savings. 
Making this choice efficiently requires inexpensive signals for assessing whether draft KV entries are acceptable. We refer to these signals as evidence.
Acceptable drafts can then be used, while others receive further computation that reuses completed work. Motivated by these requirements, we introduce \emph{Self-Speculative Prefill} (\framework), which casts KV-cache construction as verification-guided compute allocation across the model lifecycle (Figure~\ref{fig:ssp-overview}). Main contributions are:

\begin{enumerate}
\item \textbf{Verification-guided cache construction.} \framework casts KV-cache construction as a per-unit decision through \emph{construction}, \emph{verification}, \emph{routing}, and \emph{fallback}.
\item \textbf{Theoretical error boundaries.} We decompose construction error into an interface-determined information floor and a finite-capacity term, bound verification error by the distinguishability of the available evidence, and show that the two routing errors differ in whether fallback can repair them.
\item \textbf{A joint realization of all four components.} \method constructs draft KV entries using low-rank residual KV maps over frozen base projections (construction), assesses the drafts using a training-free, attention-weighted verification score (verification), uses token-level routing to select aggressive acceptance or continuation to a conservative anchor (routing), and resumes rejected tokens from retained verification-boundary states without replaying the prefix (fallback).
\item \textbf{System implementation and comprehensive evaluation.} We implement \method on vLLM \citep{kwon2023pagedattention} and evaluate quality and efficiency under a consistent accounting boundary. Across evaluated models and profiles, \method improves average quality on LongBench and RepoBench by up to 7.47 points over POP and achieves RULER TTFT speedups over POP of up to $1.25\times$/$1.34\times$ at 32K/128K. On Llama-3.1-8B-Instruct, it also reduces mean prefill matmul FLOPs by up to 20.19\% relative to POP across seven downstream tasks.
\end{enumerate}

\section{Motivation and Related Work}
\label{sec:motivation-related}

\subsection{Motivation}
\label{sec:motivation}

\begin{figure}[!t]
    \centering
    \includegraphics[width=1\linewidth]{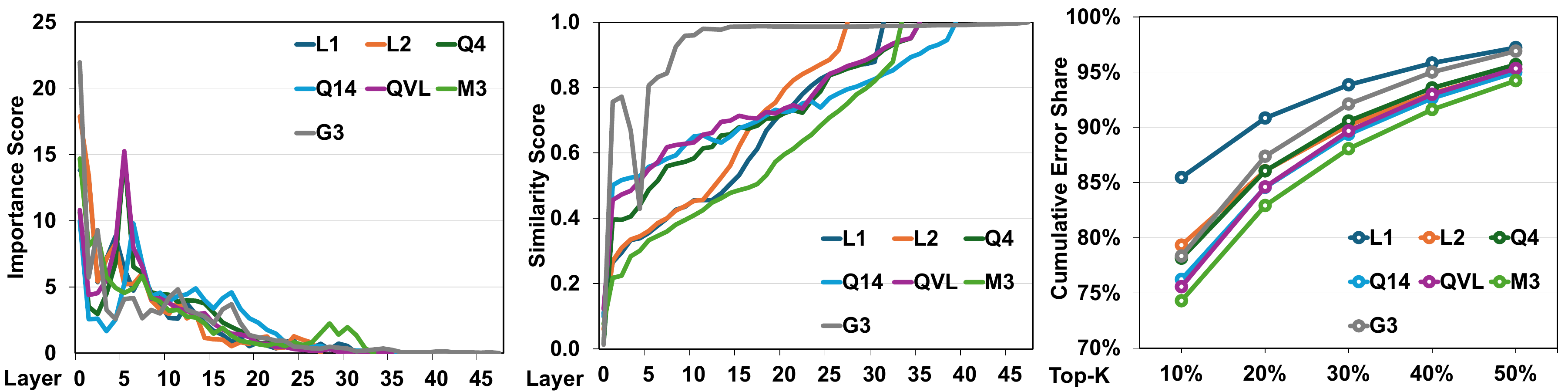}
\vspace{-11pt}
\caption{\textbf{Prefill diagnostics on seven models.} Layer importance (left), similarity to later layer inputs (middle), and cumulative share of full-suffix attention-weighted construction error contributed by the highest-error token fractions, averaged equally over requests (right). Llama-3.1-8B-Instruct (L1), Llama-3.2-3B-Instruct (L2), Qwen3-4B-Instruct-2507 (Q4), Qwen3-14B (Q14), Qwen3-VL-8B-Instruct (QVL), Ministral-3-8B-Instruct-2512-BF16 (M3), Gemma-3-12B-it (G3).}
    \label{fig:ssp-layerwise-motivation}
\vspace{-11pt}
\end{figure}

We examine opportunities for early exit, KV construction, and selective computation through three diagnostics (Figure~\ref{fig:ssp-layerwise-motivation}). The \emph{importance score} measures each layer's share of request-normalized squared token-gate gradients of continuation negative log-likelihood. The \emph{similarity score} measures alignment between anchor states and later layer inputs. Finally, we measure how POP's full-suffix attention-weighted construction error is distributed across tokens. Appendix~\ref{app:score-definitions} defines the diagnostics.

\textbf{Insight 1: earlier layers carry most of the prefill importance.} Importance concentrates in the first half of the model, motivating early exit. Model-dependent peaks caution against a universal exit depth. This local gradient diagnostic does not measure task loss from removing layers.

\textbf{Insight 2: deeper states align more closely with later layer inputs.} Similarity generally increases with depth, motivating KV construction from saved anchor states. Deeper anchors offer better alignment but less computation to skip. Normalization and projection still determine KV fidelity.

\textbf{Insight 3: construction error is concentrated in a minority of tokens.} Deeper anchors save more prefill computation but can reduce output quality, creating a quality-speed trade-off. We observe that the associated construction error is highly uneven across tokens. Measuring POP's full-suffix attention-weighted construction error against exact KVs, we rank nonfinal tokens within each request. 
Across seven models, the top 20\% account for $>$82\% of weighted error, and the top 50\% account for $>$94\%. 
This concentration motivates verifying drafts and selectively allocating further computation to break the quality-speed trade-off. The ranking uses full-suffix information for diagnosis. Whether cheap evidence identifies useful routes is tested by the routing controls in Section~\ref{sec:mechanism-ablation}.

\subsection{Related Work}
\label{sec:related}

\textbf{Model pruning and layer skipping.} Wanda \citep{sun2024wanda}, SliceGPT \citep{ashkboos2024slicegpt}, and ShortGPT \citep{men2025shortgpt} remove weights, dimensions, or layers, while Router-Tuning \citep{he2025routertuning} and LayerSkip \citep{elhoushi2024layerskip} support adaptive depth. KV Prediction \citep{horton2024kvprediction}, POP \citep{he2026pop}, and SwiftKV \citep{qiao2025swiftkv} reduce prefill depth while constructing the missing K/V rows for the full-depth decoder. ACSSP adds verification-guided token routes and low-rank residual KV maps to pruning-based construction, keeping backbone weights frozen. Section~\ref{sec:method-positioning} details constructor differences.

\textbf{Token pruning and compression.} Prompt compression \citep{jiang2023llmlingua,jiang2024longllmlingua,pan2024llmlingua2} and KV compression \citep{zhang2023h2o,li2024snapkv} reduce inputs and cache entries. SpecPrefill \citep{liu2025specprefill} and its cross-family extension \citep{upasani2026crossfamily} are draft-guided prompt compression methods in which the target processes only selected input tokens or text spans. The latter bridges different tokenizers through retokenization. FastKV \citep{jo2026fastkv} and DASH \citep{chen2026dash} limit token-state advancement. ACSSP instead constructs suffix K/V rows for exited tokens, preserving all positions.

\textbf{Sparse attention.} MInference \citep{jiang2024minference}, FlexPrefill \citep{lai2025flexprefill}, and sparse pattern sharing \citep{peng2025sparse} reduce evaluated query-key interactions. DuoAttention \citep{xiao2025duoattention} separates retrieval and streaming heads. ACSSP instead decides whether to advance a token's hidden state. Exited tokens avoid deeper query and feed-forward computation, while every active query still attends over all positions.

\textbf{Speculative inference.} Speculative decoding \citep{leviathan2023speculative,sadhukhan2025magicdec} verifies draft tokens to preserve the target distribution. Self-speculative decoding \citep{elhoushi2024layerskip,zhang2024draft} drafts from shallow layers and verifies at full depth. In SpecPrefill and its cross-family extension, `speculation' refers to selecting prompt content, without draft-KV verification or rejection-triggered continuation. SSP verifies suffix-KV drafts using available evidence and supports continuation from retained states for units with rejected drafts. Its acceptance is approximate, with request-level quality assessed empirically.

\section{Self-Speculative Prefill: Framework and Boundaries}
\label{sec:theory}

\subsection{Notation}

For a prompt $x\sim\mathcal D$ drawn from the prompt distribution, processed by a frozen decoder with $L$ layers, let $H_m(x)$ denote the exact hidden-state tensor
obtained after executing the first $m$ layers of the frozen decoder.
Given an observation $U_m=\phi_m(H_m)$, where $\phi_m$ is the observation
operator that extracts the information available to the constructor from
$H_m$, we use $Y_m$ for the exact suffix
KV cache produced by the remaining layers and $\widehat{Y}_m$ for the KV
cache constructed from $U_m$. Thus, $Y_m$ denotes native computation and
$\widehat{Y}_m$ denotes draft computation. SSP uses evidence $Z$ to decide
whether to accept a draft or continue the corresponding routing unit
to a deeper layer.

We define \framework and its theoretical boundaries. Appendix~\ref{app:proofs} gives proofs and specializations.

\subsection{SSP Mechanism}

For a request $x\sim\mathcal D$, SSP assigns each routing unit either a
draft construction path or a continuation path. A routing unit is the smallest element assigned a separate construction or continuation decision. $\mathcal I(x)$ indexes these units and $\mathcal A(x)$ contains feasible route assignments. An SSP mechanism is
\begin{equation}
  \mathfrak S=(G,V,\pi,F),
  \label{eq:ssp-tuple}
\end{equation}
where $G$ constructs draft KV entries from observations $U_m=\phi_m(H_m)$. Verification $V=(E,f_{\mathrm{ver}})$ uses $E$ to obtain \emph{evidence} $Z=(Z_u)_{u\in\mathcal I(x)}$, signals used to assess whether draft KV entries are acceptable, and computes scores or labels via a measurable $f_{\mathrm{ver}}(Z)$. Routing $\pi$ uses these assessments and permitted evidence to assign execution paths $\mathbf r(x)\in\mathcal A(x)$. Fallback $F$ specifies continuations that reuse pre-routing computation. Evidence must be available at the routing decision and may come from fixed computations or learned mechanisms. Verification need not certify exactness. Constant routes recover fixed depth reduction, one unit per request recovers request-level routing, and all-exact execution recovers Native. Appendix~\ref{app:threshold-route} defines the quality-cost objective using execution cost $c_\pi$ and request-level quality drop $d_\pi$.

Constructor-only execution accepts all predicted KV entries without
verification. SSP verifies the predicted entries and performs additional
computation only for tokens whose predictions appear unreliable. Native
execution performs the full computation for all tokens. Therefore, in terms
of downstream task quality $Q$, the intended relation is
\begin{equation}
Q_{\mathrm{Constructor\text{-}Only}}
\leq
Q_{\mathrm{ACSSP}}
\leq
Q_{\mathrm{Native}}.
\end{equation}
The following construction and verification boundaries explain the two sources
of error that determine this relation.

\subsection{KV Construction Boundaries}

Fix observations $U_m$, targets $Y_m$, and a constructor family $\mathcal G$. Their interface must match. Token-row maps observe one row of $H_m$ and predict its suffix KVs. Condition on prompt length and unit index to fix target dimensions. Assume square-integrable $Y_m$. Matrix variances use vectorization, and matrix norms are Frobenius.

\begin{theorem}[Information and capacity of a suffix KV draft]
\label{thm:proposal-boundary}
For any nonempty family $\mathcal G$ of square-integrable measurable constructors see Appendix~\ref{app:contents-2} for the full expression),
\begin{equation}
\mathcal E_{\mathcal G}^\star(m)
=
\mathcal E_{\mathrm{info}}(m)
+
\mathcal E_{\mathrm{cap}}(\mathcal G,m).
\label{eq:ssp-capacity-floor}
\end{equation}
Here, $\mathcal E_{\mathcal G}^{\star}(m)$ denotes the minimum construction
error achievable by the constructor family $\mathcal G$ at depth $m$.
$\mathcal E_{\mathrm{info}}(m)$ denotes the irreducible error caused by
information missing from the observation $U_m$, and
$\mathcal E_{\mathrm{cap}}(\mathcal G,m)$ denotes the additional error caused
by the limited capacity of $\mathcal G$.
If, additionally, $Y_m=f_m(H_m)$ with $f_m$ being $L_f$-Lipschitz, and a measurable state reconstruction $\psi$ and $g\in\mathcal G$ satisfy $(\mathbb E\lVert H_m-\psi(U_m)\rVert_F^2)^{1/2}\leq\varepsilon_U$ and $(\mathbb E\lVert f_m(\psi(U_m))-g(U_m)\rVert_F^2)^{1/2}\leq\varepsilon_{\mathcal G}$, where $\varepsilon_U$ and $\varepsilon_{\mathcal G}$ denote the state-reconstruction and constructor-approximation errors, respectively, then
\begin{equation}
 \boxed{\mathcal E_{\mathrm{info}}(m)\leq\mathcal E_{\mathcal G}^\star(m)\leq(L_f\varepsilon_U+\varepsilon_{\mathcal G})^2.}
 \label{eq:proposal-boundary-sandwich}
\end{equation}
\end{theorem}

The decomposition separates missing information from restricted constructor capacity. Increasing rank can reduce $\mathcal E_{\mathrm{cap}}$ but cannot remove a positive $\mathcal E_{\mathrm{info}}$. A token-row interface need not have a positive floor if its observation determines the target. Proposition~\ref{prop:rank-floor} specializes capacity to low-rank residual KV maps, whose empirical feature-span residual is not an estimate of the information floor. The upper bound requires the stated reconstruction and stability assumptions and concerns cache error, not task loss. Appendix~\ref{app:contents-2} gives the proof. Increasing rank enlarges the constructor family at a fixed interface, whereas changing the anchor changes the observation and target suffix. These are distinct design choices.

\subsection{Evidence-Based Verification Boundaries}
\label{sec:evidence-boundaries}

Fix a constructor $g$ and evidence extractor $E$, possibly fitted independently of the verifier sample. For $W=(x,u)\sim\mathcal Q_g$, where $\mathcal Q_g$ denotes the distribution of
constructor-unit pairs, let $Z=E(W)$ and define local adequacy $S=\mathbf1\{e_g(W)\leq\tau\}$, where $e_g(W)$ is the local construction discrepancy for a specified
tolerance $\tau$, distinct from the request-level drop $d_\pi$. Write $P_s=\mathcal L(Z\mid S=s)$. Including any score thresholding, a binary verifier has error $R_{\mathrm{ver}}(f_{\mathrm{ver}})=\Pr[f_{\mathrm{ver}}(Z)\neq S]$ and empirical error $\widehat R_{\mathrm{ver}}(f_{\mathrm{ver}})$ on $n$ i.i.d.\ labeled instances, where $\Pr[\cdot]$ denotes probability.

\begin{theorem}[Distinguishability and verifier complexity]
\label{thm:evidence-boundary}
The optimal error over all measurable verifiers is (see Appendix~\ref{app:contents-3} for the full expression)
\begin{equation}
 \epsilon_Z^\star
 :=
 \inf_{f_{\mathrm{ver}}}
 \Pr[f_{\mathrm{ver}}(Z)\neq S].
 \label{eq:evidence-bayes-error}
\end{equation}
When the two adequacy classes have equal probability,
$\epsilon_Z^\star=\tfrac12(1-\mathrm{TV}(P_0,P_1))$, where $\mathrm{TV}$ denotes the total variation distance. For a nonempty declared class $\mathcal V$ of measurable binary verifiers, let $\widehat{f}_{\mathrm{ver}}\in\arg\min_{f_{\mathrm{ver}}\in\mathcal V}\widehat R_{\mathrm{ver}}(f_{\mathrm{ver}})$, and let $\Gamma_n(\mathcal V,\delta)$ simultaneously bound $|R_{\mathrm{ver}}(f_{\mathrm{ver}})-\widehat R_{\mathrm{ver}}(f_{\mathrm{ver}})|$ for every $f_{\mathrm{ver}}\in\mathcal V$ with probability at least $1-\delta$. Then, with that probability,
\begin{equation}
 \boxed{\epsilon_Z^\star\leq R_{\mathrm{ver}}(\widehat{f}_{\mathrm{ver}})\leq\epsilon_Z^\star+\epsilon_{\mathrm{app}}(\mathcal V,Z)+2\Gamma_n(\mathcal V,\delta),}
 \label{eq:evidence-upper}
\end{equation}
where $\epsilon_{\mathrm{app}}(\mathcal V,Z)=\inf_{f_{\mathrm{ver}}\in\mathcal V}R_{\mathrm{ver}}(f_{\mathrm{ver}})-\epsilon_Z^\star\geq0$.
\end{theorem}

Overlapping class-conditional evidence creates a Bayes error floor that verifier capacity alone cannot remove. Richer evidence cannot increase this floor (Proposition~\ref{prop:evidence-refinement}), but the maximum used to form a verification score need not become more informative with a wider window (Appendix~\ref{app:attention-sensitivity}). Appendix~\ref{app:contents-3} gives finite-class bounds and sampling conditions. Correlated tokens are not independent instances. The ERM upper bound applies to labeled error minimization, not acceptance-rate calibration. The latter selects a deployment route fraction whose request-level quality must be evaluated separately. Constructor fidelity and evidence informativeness are therefore separate objectives. Lower mean cache error need not make the remaining inadequate drafts easier to identify. The map, random-routing, and verification comparisons in Section~\ref{sec:mechanism-ablation} examine these design consequences.

\subsection{Routing, Fallback, and Error Consequences}
\label{sec:routing-fallback}

False acceptance leaves an inadequate draft in the cache, whereas false rejection incurs continuation cost. Exact fallback avoids additional approximation error only with exact inputs and cache dependencies. ACSSP instead uses conservative maps and hybrid attention, so rejection does not guarantee recovery to Native. Neither construction error nor local verification error alone certifies coupled request-level quality, which Section~\ref{sec:mechanism-ablation} evaluates alongside execution cost.

\subsection{Existing Methods in the SSP Framework}
\label{sec:method-positioning}

\textbf{Architecture and pre-training methods.} YOCO \citep{sun2024yoco} constructs shared global KVs from self-decoder outputs. CED \citep{deepseek2026v41flash} projects causal-encoder outputs into global KVs. HySparse2 \citep{wei2026hysparse2} projects self-decoder layer inputs using cross-decoder K/V weights and shares the results with sparse layers. Pretraining adapts each model to these native cache interfaces without online draft verification.

\textbf{Post-training methods.} POP \citep{he2026pop} constructs suffix KVs from earlier states using frozen projections, without construction-specific adaptation or online verification. SwiftKV \citep{qiao2025swiftkv} uses earlier states with adapted QKV projections, relying on self-distillation to preserve output quality. Both can be viewed as special cases of SSP that directly accept all constructed KV entries without verification or fallback. ACSSP adds verification-guided token routes to low-rank residual KV mapping with frozen original weights.

\section{ACSSP: Aggressive-Conservative Self-Speculative Prefill}
\label{sec:method}

Algorithm~\ref{alg:acssp} summarizes ACSSP. The following subsections detail low-rank residual KV mapping, training-free verification, and aggressive-conservative token routing.

\begin{algorithm}[t]
\caption{ACSSP Prefill}
\label{alg:acssp}
\begin{algorithmic}[1]
\Require Prompt of length $n$; depths $(a,v,c)$; threshold $\tau_s$
\Ensure KV cache; first-token logits

\State Run to depth $a$ and construct draft K/V entries $\widehat K^{(a)},\widehat V^{(a)}$
\State Continue natively to depth $v$
\For{each non-final token $j$}
    \State Verify $\widehat K_j^{(a)},\widehat V_j^{(a)}$ against the native states at $v$
          to obtain score $s_j$
    \If{$s_j\le\tau_s$}
        \State Accept $\widehat K_j^{(a)},\widehat V_j^{(a)}$ into the KV cache
               \Comment{aggressive}
    \Else
        \State Continue $j$ from $v$ to $c$, construct $\widehat K_j^{(c)},\widehat V_j^{(c)}$ for the remaining layers
               \Comment{conservative}
    \EndIf
\EndFor
\State Run the last token to full depth to obtain the first-token logits
\State \Return the KV cache and first-token logits
\end{algorithmic}
\end{algorithm}

\subsection{Low-Rank Residual KV Mapping}

Layers are indexed $0,\ldots,L-1$. We use integer depths $0\leq a<v\leq c<L$, with $H_m$ denoting the native state after $m$ layers. For token set $\mathcal J$, a low-rank residual KV map constructs missing K/V rows from the saved anchor state $H_{m,\mathcal J}$. We use $K$ and $V$ for native keys and values, and
$\widehat K$ and $\widehat V$ for their constructed counterparts. Let $\widetilde H_{\ell\mid m,\mathcal J}=\mathrm{Norm}_\ell(H_{m,\mathcal J})$ apply target layer $\ell$'s frozen attention normalization. Here, $W_{K,\ell}$ and $W_{V,\ell}$ are the frozen key and value projection
matrices, while $U_{K,\ell}^{(m)}$, $V_{K,\ell}^{(m)}$,
$U_{V,\ell}^{(m)}$, and $V_{V,\ell}^{(m)}$ are learned low-rank factors. We use a low-rank residual $UV^\top$ to correct cross-layer representation mismatch while retaining the frozen base projection. The factors learn a small set of feature directions and map them into KV corrections, keeping parameter and computation costs low. Each KV map adds a low-rank residual correction to the target layer's frozen base projection:
\begin{align}
 \widehat K_{\ell,\mathcal J}^{(m)}
 &=\mathrm{RoPE}_{\ell}\!\left(\widetilde H_{\ell\mid m,\mathcal J}
   [W_{K,\ell}+U_{K,\ell}^{(m)}V_{K,\ell}^{(m)\top}]\right), \nonumber\\
 \widehat V_{\ell,\mathcal J}^{(m)}
 &=\widetilde H_{\ell\mid m,\mathcal J}
   [W_{V,\ell}+U_{V,\ell}^{(m)}V_{V,\ell}^{(m)\top}].
 \label{eq:acssp-map}
\end{align}
RoPE preserves original token positions. Each residual correction has rank at most $r$. The sum of the base projection and its correction need not be low-rank. Only the low-rank factors are fitted, while the backbone, normalizations, positional encoding, and base projections remain frozen. Proposition~\ref{prop:rank-floor} in Appendix~\ref{app:map-capacity} characterizes the family's empirical least-squares capacity. Actual training uses teacher-forced trajectory distillation over $H$ continuation steps:
\begin{equation}
 \mathcal L_{\mathrm{map}}
 =\frac1H\sum_{t=1}^{H}
 \mathrm{KL}\!\left(p_t^{\mathrm{native}}\,\|\,
 p_t^{\mathrm{map}}\right).
 \label{eq:map-objective}
\end{equation}
Here, $\mathcal L_{\mathrm{map}}$ denotes the KV-map training loss,
$p_t^{\mathrm{native}}$ and $p_t^{\mathrm{map}}$ are the next-token
distributions at continuation step $t$ under native and mapped KV caches,
respectively, and $\mathrm{KL}$ denotes the Kullback--Leibler divergence. Both distributions use the same continuation prefix. Maps are fitted on exact native anchors (Appendix~\ref{app:map-training}). Conservative deployment uses the hybrid continuation state
$\widetilde H_c$ in place of the native state $H_c$, and this difference is
included in evaluation. Zero residuals recover the base projection on the anchor, not native suffix KVs.

\subsection{Training-Free Verification Band}

Native Q/K/V tensors from $[a,v)$ and draft discrepancies provide token evidence $Z_j$, summarized by $s_j=f_{\mathrm{ver}}(Z_j)$. For prompt length $n$ and query-window size $W$, score rows $\mathcal R=\{1,\ldots,n-1\}$ using the final $\min\{W,n\}$ query positions $\mathcal Q_W$. For $q\in\mathcal Q_W$, $h$ denotes a query head,
$\kappa(h)$ its KV head, $A_{qj}^{(\ell,h)}$ the attention weight from $q$
to token $j$, and $\lambda_q$ the number of visible KV positions. With $\Delta K=\widehat K^{(a)}-K$ and $\Delta V=\widehat V^{(a)}-V$, define
\begin{equation}
 s_j=\max_{\substack{\ell\in[a,v),\ q\in\mathcal Q_W,\ h}}
 \lambda_q A_{qj}^{(\ell,h)}
 \left(
 \frac{\lVert\Delta K_{\ell j\kappa(h)}\rVert_2}{\operatorname{RMS}(K_{\ell\kappa(h)})}
 +\frac{\lVert\Delta V_{\ell j\kappa(h)}\rVert_2}{\operatorname{RMS}(V_{\ell\kappa(h)})}
 \right).
 \label{eq:verification-score}
\end{equation}
For a key or value tensor $X$, $\operatorname{RMS}(X_{\ell\kappa})=(\lVert X_{\ell,1:n,\kappa}\rVert_F^2/(nd_h)+\varepsilon_{\mathrm{num}})^{1/2}$, with head dimension $d_h$ and positive numerical floor $\varepsilon_{\mathrm{num}}$. The maximum retains discrepancies salient to any observed head, query, or layer. $\lambda_q$ compensates for uniform attention's $1/\lambda_q$ scale without ensuring length invariance. Thresholds are recalibrated when the evidence configuration changes.

\textbf{Attention sensitivity.} Both key and value perturbations affect attention output through the row's attention weight. The score retains this weighting but omits direction, query norm, and value spread. It is a sensitivity proxy, not a finite-error bound (Appendix~\ref{app:attention-sensitivity}).

Scoring reuses native tensors, adding $O(Wn)$ query-key interactions per verification layer, draft construction, and row reductions without materializing full attention. It has no learned parameters, and exact $H_v$ states are retained for continuation.

\subsection{Aggressive-Conservative Routing}

A frozen profile $\theta=(a,v,c,r,W,\tau_s)$ specifies anchors $a/v/c$, rank, query window, and threshold, allowing a predeclared threshold schedule by input length. Token $j$ follows
\begin{equation}
 \operatorname{route}_\theta(j)=
 \begin{cases}
 A\;\text{(exit at }v\text{)}, & j<n,\ s_j\leq\tau_s,\\
 C\;\text{(continue to }c\text{)}, & j<n,\ s_j>\tau_s,\\
 \text{full-depth execution}, & j=n.
 \end{cases}
 \label{eq:acssp-gate}
\end{equation}
Let $\mathcal I_A$ and $\mathcal I_C$ denote aggressive and conservative nonfinal tokens. After routing, aggressive rows replace native KVs in $[a,v)$ with scored drafts and use mapped KVs thereafter. In $[v,c)$, queries $\mathcal I_C\cup\{n\}$ execute against the full hybrid cache with original positions and causal masks. At $c$, conservative tokens switch to mapped KVs. Only token $n$ produces the first logits. Active queries shrink from $n$ to $|\mathcal I_C|+1$ and finally one, while cache coverage remains complete. Continuation starts from exact states $H_v$ but becomes approximate through hybrid attention. Coverage calibration chooses the threshold. The conditional decision-theoretic interpretation appears in Appendix~\ref{app:threshold-route}.

The depths $a,v,c$ set the construction representation, verification boundary, and continuation endpoint. Aggressive routing saves native token updates only in $[v,c)$ relative to an all-conservative route with the same band. Net savings require avoided work to exceed mapping, verification, routing, and data movement. Appendix~\ref{app:acssp-cost} derives the condition under which the saved
computation exceeds the construction, verification, routing, and data
movement overhead.

\begin{table}[!htbp]
\vspace{-11pt}
\centering
\caption{LongBench and RepoBench quality across models. F, B, and S denote the Fast, Balanced, and Safe profiles of \method, respectively. NarrativeQA (NQA), Qasper (QAS), MultiFieldQA-en (MFQA), HotpotQA (HQA), 2WikiMultihopQA (2Wiki), MuSiQue (MSQ), and RepoBench-C (RBC). Appendix Table~\ref{tab:all-model-profile-quality} gives the full seven-model comparison.}
\label{tab:main-quality}
\maintablefont
\setlength{\tabcolsep}{1.5pt}
\renewcommand{\arraystretch}{0.95}
\begin{tabularx}{\linewidth}{>{\raggedright\arraybackslash}p{86pt}*{8}{Y}}
\toprule
Method & NQA & QAS & MFQA & HQA & 2Wiki & MSQ & RBC & Avg. \\
\midrule
\multicolumn{9}{l}{\textbf{Llama-3.1-8B-Instruct}} \\
Native & 27.54 & 44.73 & 56.08 & 57.55 & 49.63 & 33.01 & 66.07 & 47.80 \\
POP & 27.90 & 43.19 & 53.93 & 54.09 & 47.13 & 29.02 & 58.56 & 44.83 \\
SwiftKV & 29.15 & 45.76 & 55.58 & 56.06 & 43.74 & 31.30 & 65.96 & 46.79 \\
\rowcolor{acssprow}
\method-F & 27.94 & 42.53 & 53.80 & 56.92 & 46.49 & 26.86 & 60.09 & 44.95 \\
\rowcolor{acssprow}
\method-B & 29.37 & 42.03 & 53.94 & 57.81 & 47.51 & 31.94 & 61.88 & 46.35 \\
\rowcolor{acssprow}
\method-S & 29.80 & 44.12 & 53.06 & 56.73 & 49.49 & 31.20 & 63.48 & 46.84 \\
\midrule
\multicolumn{9}{l}{\textbf{Llama-3.2-3B-Instruct}} \\
Native & 25.09 & 39.99 & 50.69 & 53.09 & 39.15 & 25.06 & 62.79 & 42.27 \\
POP & 20.12 & 33.07 & 44.44 & 45.76 & 33.24 & 19.07 & 55.42 & 35.87 \\
\rowcolor{acssprow}
\method-F & 19.97 & 33.03 & 45.11 & 47.26 & 32.10 & 21.56 & 56.24 & 36.47 \\
\rowcolor{acssprow}
\method-B & 21.49 & 37.50 & 48.86 & 52.99 & 37.35 & 24.01 & 62.12 & 40.62 \\
\rowcolor{acssprow}
\method-S & 22.99 & 39.54 & 48.43 & 52.51 & 39.16 & 21.70 & 61.88 & 40.89 \\
\midrule
\multicolumn{9}{l}{\textbf{Qwen3-14B}} \\
Native & 28.02 & 45.68 & 53.65 & 63.53 & 54.32 & 40.47 & 70.46 & 50.88 \\
POP & 25.95 & 44.36 & 46.71 & 59.05 & 44.83 & 32.70 & 66.17 & 45.68 \\
\rowcolor{acssprow}
\method-B & 25.53 & 47.01 & 47.84 & 57.73 & 42.16 & 38.21 & 68.71 & 46.74 \\
\rowcolor{acssprow}
\method-S & 27.88 & 46.37 & 51.27 & 61.95 & 49.70 & 39.39 & 70.48 & 49.58 \\
\midrule
\multicolumn{9}{l}{\textbf{Ministral-3-8B-Instruct-2512-BF16}} \\
Native & 27.34 & 45.47 & 44.98 & 61.28 & 54.74 & 38.71 & 69.86 & 48.91 \\
POP & 22.82 & 36.50 & 38.70 & 47.32 & 43.14 & 28.62 & 52.62 & 38.53 \\
\rowcolor{acssprow}
\method-B & 27.23 & 40.78 & 43.95 & 53.65 & 47.58 & 34.61 & 59.51 & 43.90 \\
\rowcolor{acssprow}
\method-S & 29.47 & 41.79 & 44.46 & 57.64 & 51.47 & 34.61 & 62.59 & 46.00 \\
\bottomrule
\end{tabularx}
\vspace{-11pt}
\end{table}

\section{Experiments}
\label{sec:evaluation}

\subsection{Setup}
\label{sec:evaluation-setup}
\label{sec:system}

\textbf{Models.} We evaluate seven models spanning 3B-14B parameters. Table~\ref{tab:main-quality} reports quality results for Llama-3.1-8B-Instruct \citep{grattafiori2024llama3}, Llama-3.2-3B-Instruct, Qwen3-14B \citep{yang2025qwen3}, and Ministral-3-8B-Instruct-2512-BF16 \citep{liu2026ministral3}. Qwen3-4B-Instruct-2507, Qwen3-VL-8B-Instruct \citep{bai2025qwen3vltechnicalreport}, and Gemma-3-12B-it \citep{gemmateam2025gemma3technicalreport} extend the comparison to additional architectures. Appendices~\ref{app:quality-protocol} and~\ref{app:extended-efficiency} give checkpoint details and complete results.

\textbf{Methods.} We compare \method with full-depth prefill (Native), POP \citep{he2026pop}, and SwiftKV \citep{qiao2025swiftkv}. POP constructs missing KVs using frozen projections at a fixed exit depth. SwiftKV uses distilled attention projections, evaluated through its released SingleInputKV checkpoint based on Llama-3.1-8B-Instruct. Section~\ref{sec:broader-baselines} additionally compares FastKV \citep{jo2026fastkv} and DASH \citep{chen2026dash}. \method adapts only low-rank residual KV maps, keeping all original model weights, including the decoder, unchanged. Fast, Balanced, and Safe share one set of rank-64 KV maps and differ only in construction anchor, verification query window, and routing threshold (Table~\ref{tab:acssp-profiles} and Appendix~\ref{app:map-training}). Compared with SwiftKV, \method reduces trainable parameters per adapted $d\times q$ KV projection from $dq$ to $r(d+q)$. Each map-fitting run uses 134.25M sampled prompt tokens, versus SwiftKV's reported 1.36B cumulative training tokens (Appendix~\ref{app:map-training}). Together with the frozen backbone, these advantages enable easier adaptation and more flexible deployment.

\begin{figure}[!htbp]
\centering
\includegraphics[width=1\linewidth]{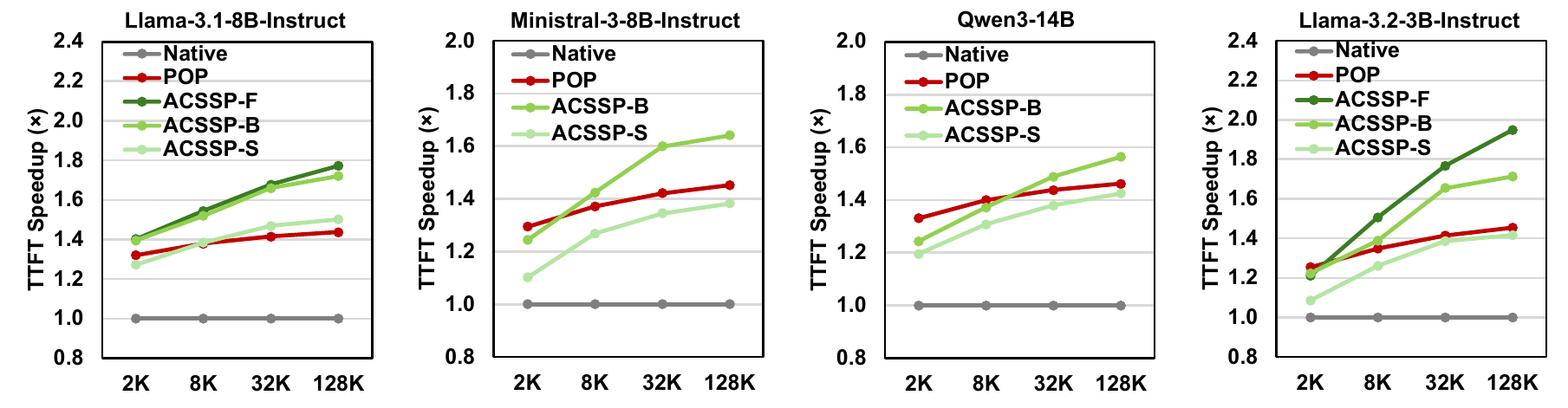}
\vspace{-22pt}
\caption{RULER TTFT speedup over Native. Ministral-3-8B-Instruct denotes Ministral-3-8B-Instruct-2512-BF16. See Appendix Table~\ref{tab:all-model-profile-speed} for all models and input token throughput.}
\label{fig:context-speedup}
\end{figure}

\textbf{Benchmarks.} We evaluate six LongBench \citep{bai2024longbench} QA tasks using F1 and the RepoBench-C 32K subset \citep{liu2024repobench} using edit similarity (ES), totaling 1,450 examples. Average quality is the unweighted mean of the seven task scores. Single-needle RULER \citep{hsieh2024ruler} measures TTFT scaling at 2K/8K/32K/128K. Adapted RULER QA$_2$ evaluates accuracy and TTFT at 32K/128K, with accuracy scored by case-insensitive answer substring matching. Downstream timing covers all seven tasks, with HotpotQA (HQA) and RepoBench-C (RBC) highlighted in the main text. TTFT speedup divides matched Native mean latency by method mean latency, and cross-task speedup averages task-wise ratios. Detailed benchmark configurations appear in Appendices~\ref{app:quality-protocol} and~\ref{app:timing-protocol}.

\textbf{Implementation details.} \method uses KV maps with rank-64 residual corrections. Fast, Balanced, and Safe profiles vary construction anchors, verification query windows, and routing thresholds. Calibration uses disjoint design traces, with one frozen threshold schedule shared by quality and timing within each experiment group. Our vLLM implementation runs on NVIDIA A800 GPUs (80\,GB) with BF16 weights and KV caches, batch size 1, and matched tensor parallelism. End-to-end timing includes mapping, verification, routing, active-row compaction, cache materialization, and tensor-parallel synchronization. Appendices~\ref{app:map-training} and~\ref{app:timing-protocol} detail implementation settings.

\subsection{Main Results}
\label{sec:main-results}

\begin{wraptable}{R}{0.45\textwidth}
\vspace{-22pt}
\centering
\caption{HQA F1, RBC edit similarity (ES), and TTFT speedup ($\times$).}
\label{tab:downstream-speedup}
\maintablefont
\setlength{\tabcolsep}{1.5pt}
\setlength{\aboverulesep}{1.5pt}
\setlength{\belowrulesep}{1.5pt}
\renewcommand{\arraystretch}{0.9}
\begin{tabularx}{\linewidth}{l*{4}{Y}}
\toprule
 & \multicolumn{2}{c}{HQA} & \multicolumn{2}{c}{RBC} \\
\cmidrule(lr){2-3}\cmidrule(lr){4-5}
Method & F1 & $\times$ & ES & $\times$ \\
\midrule
\multicolumn{5}{l}{\textbf{Llama-3.1-8B-Instruct}} \\
Native & 57.55 & 1.000 & 66.07 & 1.000 \\
POP & 54.09 & 1.394 & 58.56 & 1.404 \\
SwiftKV & 56.06 & 1.867 & 65.96 & 1.885 \\
\rowcolor{acssprow}
\method-F & 56.92 & 1.583 & 60.09 & 1.615 \\
\rowcolor{acssprow}
\method-B & 57.81 & 1.532 & 61.88 & 1.476 \\
\rowcolor{acssprow}
\method-S & 56.73 & 1.376 & 63.48 & 1.394 \\
\midrule
\multicolumn{5}{l}{\textbf{Llama-3.2-3B-Instruct}} \\
Native & 53.09 & 1.000 & 62.79 & 1.000 \\
POP & 45.76 & 1.377 & 55.42 & 1.396 \\
\rowcolor{acssprow}
\method-F & 47.26 & 1.589 & 56.24 & 1.477 \\
\rowcolor{acssprow}
\method-B & 52.99 & 1.510 & 62.12 & 1.554 \\
\rowcolor{acssprow}
\method-S & 52.51 & 1.277 & 61.88 & 1.314 \\
\midrule
\multicolumn{5}{l}{\textbf{Qwen3-14B}} \\
Native & 63.53 & 1.000 & 70.46 & 1.000 \\
POP & 59.05 & 1.416 & 66.17 & 1.423 \\
\rowcolor{acssprow}
\method-B & 57.73 & 1.429 & 68.71 & 1.381 \\
\rowcolor{acssprow}
\method-S & 61.95 & 1.326 & 70.48 & 1.338 \\
\midrule
\multicolumn{5}{l}{\textbf{Ministral-3-8B-Instruct-2512-BF16}} \\
Native & 61.28 & 1.000 & 69.86 & 1.000 \\
POP & 47.32 & 1.392 & 52.62 & 1.407 \\
\rowcolor{acssprow}
\method-B & 53.65 & 1.496 & 59.51 & 1.453 \\
\rowcolor{acssprow}
\method-S & 57.64 & 1.295 & 62.59 & 1.315 \\
\bottomrule
\end{tabularx}
\vspace{-22pt}
\end{wraptable}

\textbf{Quality gains across model families.} ACSSP-B improves the seven-task average over POP on all seven models. Gains on the four main models are 1.52 points for Llama-3.1-8B-Instruct, 4.75 for Llama-3.2-3B-Instruct, 1.06 for Qwen3-14B, and 5.37 for Ministral (Table~\ref{tab:main-quality}). Safe further raises Ministral-3-8B-Instruct-2512-BF16's score to 46.00, a 7.47-point gain over POP. These gains extend across model families (Appendix Table~\ref{tab:all-model-profile-quality}).

\textbf{Prefill acceleration across context lengths.} On the single-needle workload, ACSSP-B exceeds POP's speedup at 32K and 128K on all four main models (Figure~\ref{fig:context-speedup}). Its 128K speedups are $1.721\times$, $1.713\times$, $1.564\times$, and $1.641\times$ on Llama-3.1-8B-Instruct, Llama-3.2-3B-Instruct, Qwen3-14B, and Ministral-3-8B-Instruct-2512-BF16. Fast reaches $1.767\times$ at 32K and $1.948\times$ at 128K on Llama-3.2-3B-Instruct. 

\textbf{Downstream quality and speed.} ACSSP-B improves both HQA and RBC quality and TTFT over POP on Llama-3.1-8B-Instruct, Llama-3.2-3B-Instruct, and Ministral-3-8B-Instruct-2512-BF16 (Table~\ref{tab:downstream-speedup}). Across all tasks in Table~\ref{tab:main-quality}, ACSSP-B improves both mean quality and mean task-wise speedup over POP on five of seven models (Appendix Tables~\ref{tab:all-model-profile-quality} and~\ref{tab:all-model-seven-task-speed}). On Qwen3-14B and Gemma-3-12B-it, ACSSP improve mean quality at lower mean speedup.

\textbf{Long-context QA.} On adapted RULER QA$_2$ at 32K/128K, \method improves accuracy by up to 19.00 percentage points and achieves up to $1.32\times$ TTFT speedup over POP across evaluated models and profiles (Appendix Table~\ref{tab:ruler-quality}). At 128K, ACSSP-B improves both reported metrics on five models and matches POP's accuracy with higher speed on Llama-3.1-8B-Instruct. 

\par\WFclear

\FloatBarrier
\subsection{Mechanism Analyses and Ablations}
\label{sec:mechanism-ablation}

\begin{figure}[!htbp]
\centering
\includegraphics[width=\linewidth]{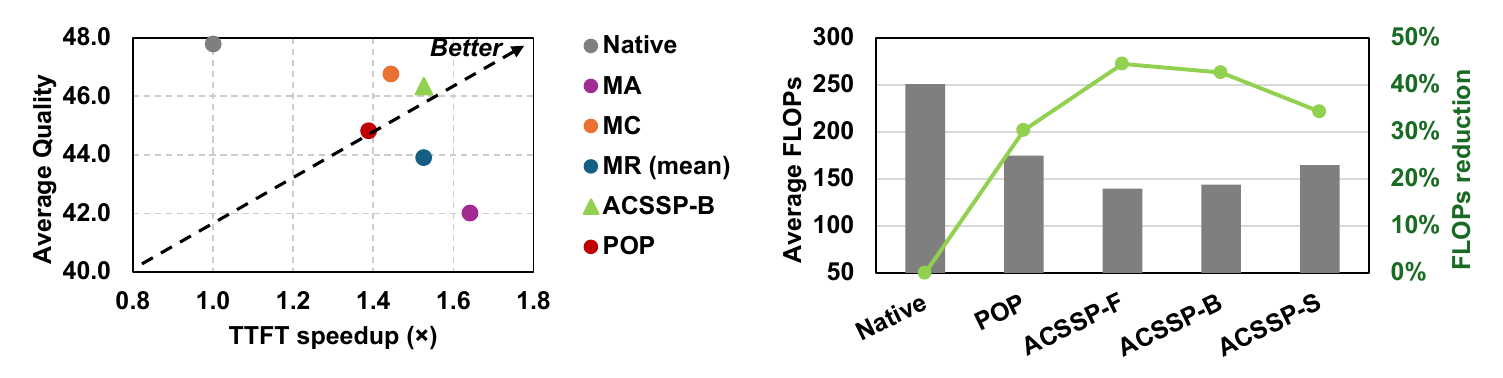}
\vspace{-22pt}
\caption{Llama-3.1-8B-Instruct seven-task analysis. \textbf{Left:} mean quality versus mean task-wise TTFT speedup. \textbf{Right:} mean prefill matmul FLOPs (bars, TFLOPs/request) and reduction relative to Native (line), including mapping and verification.}
\label{fig:component-tradeoff}
\end{figure}

\textbf{Verification-guided routing.} Figure~\ref{fig:component-tradeoff} (left) compares ACSSP-B with aggressive-only (MA), conservative-only (MC), and random routing (MR). At matched per-request aggressive counts, ACSSP-B gains 2.44 quality points over MR (46.35 versus 43.91) at the same rounded mean speedup ($1.526\times$). It recovers 4.33 points over MA and raises speedup over MC from $1.444\times$ to $1.526\times$ for a 0.42-point quality decrease. ACSSP-B also improves both averages over POP. These controls support verification-guided token selection (Appendix Tables~\ref{tab:component-ablation} and~\ref{tab:component-seven-task-speed}).

\textbf{Compute savings after overhead.} Figure~\ref{fig:component-tradeoff} (right) shows mean FLOPs reductions of 44.42\%/42.59\%/34.32\% for ACSSP-F/B/S relative to Native, versus POP's 30.36\%. ACSSP-F reduces POP's 174.791 TFLOPs/request to 139.495, saving 20.19\% after including mapping and verification matmuls. Appendix~\ref{app:prefill-flops} details the accounting and operator breakdown.

\textbf{Low-rank residual KV mapping and verification.} At anchor 22, low-rank residual KV mapping improves all seven task scores over POP, raising mean quality from 44.83 to 47.03 and RBC by 5.23 points (Table~\ref{tab:llama-pop-verification-quality}). With frozen projections, POP-W24-Native improves five task scores and raises the mean to 45.60, including gains of 2.97 on HQA and 2.32 on 2Wiki. Both learned construction and verification-guided continuation improve quality, with different costs. MAP retains $1.424\times$ RULER speedup at 128K, whereas POP-W24-Native achieves $1.223\times$ and lowers RBC quality. ACSSP combines learned maps with selective continuation to offer a faster operating point.

\begin{table}[!htbp]
\vspace{-11pt}
\centering
\caption{Effects of low-rank residual KV mapping and verification-guided routing on Llama-3.1-8B-Instruct. We report seven-task quality and RULER TTFT speedup ($\times$) over Native at 32K/128K.}
\label{tab:llama-pop-verification-quality}
\maintablefont
\setlength{\tabcolsep}{1.5pt}
\renewcommand{\arraystretch}{0.95}
\begin{tabularx}{\linewidth}{>{\raggedright\arraybackslash}p{86pt}*{10}{Y}}
\toprule
Method & NQA & QAS & MFQA & HQA & 2Wiki & MSQ & RBC & Avg. & 32K & 128K \\
\midrule
Native & 27.54 & 44.73 & 56.08 & 57.55 & 49.63 & 33.01 & 66.07 & 47.80 & 1.000 & 1.000 \\
POP-$m_{22}$ & 27.90 & 43.19 & 53.93 & 54.09 & 47.13 & 29.02 & 58.56 & 44.83 & 1.414 & 1.439 \\
\rowcolor{acssprow}
POP-W24-Native & 25.84 & 44.32 & 55.08 & 57.06 & 49.45 & 30.14 & 57.28 & 45.60 & 1.244 & 1.223 \\
\rowcolor{acssprow}
MAP-$m_{22}$ & 29.56 & 44.46 & 54.41 & 55.85 & 50.77 & 30.40 & 63.79 & 47.03 & 1.379 & 1.424 \\
\bottomrule

\end{tabularx}
\vspace{-5.5pt}
\end{table}

\FloatBarrier

\subsection{Broader Comparison with State-of-the-Art}
\label{sec:broader-baselines}


\begin{wraptable}{r}{0.40\textwidth}
\vspace{-22pt}
\centering
\caption{Llama-3.1-8B-Instruct: average quality and 32K RULER TTFT speedup ($\times$) over Native.}
\label{tab:sota-tradeoff}
\maintablefont
\setlength{\tabcolsep}{2pt}
\renewcommand{\arraystretch}{0.95}
\begin{tabularx}{\linewidth}{@{}l*{2}{Y}@{}}
\toprule
Method & Avg. & Speedup \\
\midrule
Native & 47.80 & 1.000 \\
FastKV & 46.08 & 1.656 \\
DASH ($\rho{=}1/3$) & 39.79 & 1.311 \\
DASH ($\rho{=}2/3$) & 33.14 & 1.793 \\
\method-F & 44.95 & 1.678 \\
\method-B & 46.35 & 1.660 \\
\method-S & 46.84 & 1.469 \\
\bottomrule
\end{tabularx}
\vspace{-11pt}
\end{wraptable}

\textbf{Baselines.} Table~\ref{tab:sota-tradeoff} extends the comparison with FastKV \citep{jo2026fastkv} and DASH \citep{chen2026dash} under the protocol of Table~\ref{tab:main-quality}. Complete results are provided in Appendix~\ref{app:broader-baselines-full} (Table~\ref{tab:sota-tradeoff-full}). Following the original paper, we evaluate DASH at two eligible-token pruning ratios, $\rho{=}1/3$ and $\rho{=}2/3$, which correspond to effective prompt-token reductions of $20\%$ and $40\%$.\par

\textbf{Quality-speed trade-off.} ACSSP yields a far better trade-off than DASH. At its $\rho{=}2/3$ setting DASH trails ACSSP-B by 13.21 points of seven-task average, and at the $\rho{=}1/3$ setting it is both slower and 6.56 points lower. Against FastKV, ACSSP-B retains a comparable speedup while raising the seven-task average quality.\par

\FloatBarrier

\section{Conclusion}

\framework formalizes self-speculative prefill through construction, verification, routing, and reusable fallback, assessing cache drafts before acceptance and selectively allocating further computation. \method makes this framework practical through low-rank residual KV maps and token-level verification and routing, preserving original model weights and full cache coverage. Across seven models, it improves mean quality over POP, with measured latency and FLOP reductions demonstrating opportunities for better quality-speed trade-offs. These results establish \framework as a principled foundation for efficient long-context inference through self-speculative prefill.

\FloatBarrier

\section*{AI Use Statement}

We used generative AI tools to assist with writing and polishing the manuscript, retrieving and discovering relevant literature, and developing proofs of mathematical claims. Writing assistance focused on clarity, organization, and consistency of terminology. Retrieval assistance supported the identification of related work. The authors checked the cited sources and their relevance. Mathematical assistance contributed to drafting the proofs of Proposition~\ref{prop:threshold-route} and Proposition~\ref{prop:evidence-refinement} in Appendices~\ref{app:threshold-route} and~\ref{app:contents-3}. The authors independently re-derived these proofs and checked each step against the stated assumptions. We also used AI tools to assist with code editing and debugging, with the resulting code tested against experimental records.

The authors reviewed and revised all AI-assisted content, verified references and technical claims against the original sources and experimental results, and take full responsibility for the accuracy, originality, and integrity of the final manuscript.

\section*{Ethics Statement}

This work studies efficient inference using pretrained language models and established public benchmarks, without recruiting human participants or collecting new user data. Public availability does not imply that the underlying corpora are free of personal information, copyrighted material, or harmful content. Use of these resources remains subject to their applicable licenses and access conditions. Prefill acceleration can lower inference costs and broaden access, but can also facilitate misuse of the underlying models. Freezing the original model weights does not remove inherited biases or guarantee unchanged safety behavior, because approximate KV caches can alter generated outputs. Our evaluations measure task quality and latency rather than safety, fairness, or suitability for high-stakes deployment. Such uses require separate evaluation of both the base model and the accelerated inference path.

\section*{Reproducibility Statement}

Our experiments use publicly available pretrained models and the PG-19, LongBench, RepoBench, and RULER datasets or benchmark generators. Section~\ref{sec:evaluation-setup} summarizes the experimental setup, and Appendix~\ref{app:quality-protocol} specifies model variants, data selection, prompt processing, decoding, and scoring. Appendix~\ref{app:map-training} details map fitting, adaptation budgets, profile settings, and threshold calibration. Appendix~\ref{app:timing-protocol} describes hardware, runtime settings, warmup, repetition, and timing aggregation. Quality and timing use the same frozen configuration within each evaluated variant. Appendices~\ref{app:extended-efficiency} and~\ref{app:component-comparisons} provide complete result tables, fixed-depth comparisons, component controls, and routing-seed statistics. Theoretical assumptions and proofs appear in Appendices~\ref{app:proofs} and~\ref{app:acssp-support}.

\bibliography{ssprefill_iclr2027}
\bibliographystyle{iclr2027_conference}

\clearpage
\appendix
\makeatletter
\setlength{\@fptop}{0pt}
\makeatother
\raggedbottom

\section*{Appendix}
\noindent \hyperref[app:proofs]{\textbf{\ref*{app:proofs}\quad SSP Framework Support}}\dotfill\pageref*{app:proofs}\par
\noindent \hspace*{1em}\hyperref[app:score-definitions]{\ref*{app:score-definitions}\quad Definitions of the Motivation Scores}\dotfill\pageref*{app:score-definitions}\par
\noindent \hspace*{1em}\hyperref[app:threshold-route]{\ref*{app:threshold-route}\quad Threshold Structure of a Separable Routing Surrogate}\dotfill\pageref*{app:threshold-route}\par
\noindent \hspace*{1em}\hyperref[app:contents-2]{\ref*{app:contents-2}\quad KV Construction Boundaries}\dotfill\pageref*{app:contents-2}\par
\noindent \hspace*{1em}\hyperref[app:contents-3]{\ref*{app:contents-3}\quad Evidence-Based Verification Boundaries}\dotfill\pageref*{app:contents-3}\par
\noindent \hyperref[app:acssp-support]{\textbf{\ref*{app:acssp-support}\quad ACSSP Method Support}}\dotfill\pageref*{app:acssp-support}\par
\noindent \hspace*{1em}\hyperref[app:map-capacity]{\ref*{app:map-capacity}\quad Low-Rank Residual KV Map Capacity}\dotfill\pageref*{app:map-capacity}\par
\noindent \hspace*{1em}\hyperref[app:attention-sensitivity]{\ref*{app:attention-sensitivity}\quad Attention Sensitivity and Verification Limitations}\dotfill\pageref*{app:attention-sensitivity}\par
\noindent \hspace*{1em}\hyperref[app:acssp-cost]{\ref*{app:acssp-cost}\quad Execution Cost and Design Trade-offs}\dotfill\pageref*{app:acssp-cost}\par
\noindent \hyperref[app:extended-evaluation]{\textbf{\ref*{app:extended-evaluation}\quad Supplementary Experiments}}\dotfill\pageref*{app:extended-evaluation}\par
\noindent \hspace*{1em}\hyperref[app:quality-protocol]{\ref*{app:quality-protocol}\quad Models, Data, and Metrics}\dotfill\pageref*{app:quality-protocol}\par
\noindent \hspace*{1em}\hyperref[app:map-training]{\ref*{app:map-training}\quad Map Training and Profile Calibration}\dotfill\pageref*{app:map-training}\par
\noindent \hspace*{1em}\hyperref[app:timing-protocol]{\ref*{app:timing-protocol}\quad Runtime and Timing Protocol}\dotfill\pageref*{app:timing-protocol}\par
\noindent \hspace*{1em}\hyperref[app:extended-efficiency]{\ref*{app:extended-efficiency}\quad Complete Quality and Efficiency Results}\dotfill\pageref*{app:extended-efficiency}\par
\noindent \hspace*{1em}\hyperref[app:single-anchor]{\ref*{app:single-anchor}\quad Fixed-Depth and Component Comparisons}\dotfill\pageref*{app:single-anchor}\par
\noindent \hspace*{1em}\hyperref[app:prefill-flops]{\ref*{app:prefill-flops}\quad Prefill FLOPs and Component Breakdown}\dotfill\pageref*{app:prefill-flops}\par
\noindent \hspace*{1em}\hyperref[app:broader-baselines-full]{\ref*{app:broader-baselines-full}\quad Complete DASH and FastKV Comparisons}\dotfill\pageref*{app:broader-baselines-full}\par

\noindent \hyperref[app:qualitative-examples]{\textbf{\ref*{app:qualitative-examples}\quad Qualitative Examples of Improvements over POP}}\dotfill\pageref*{app:qualitative-examples}\par
\noindent \hspace*{1em}\hyperref[app:qualitative-hotpotqa]{\ref*{app:qualitative-hotpotqa}\quad HotpotQA: Answering with the Requested Entity}\dotfill\pageref*{app:qualitative-hotpotqa}\par
\noindent \hspace*{1em}\hyperref[app:qualitative-repobench]{\ref*{app:qualitative-repobench}\quad RepoBench: Completing the Evaluator Return}\dotfill\pageref*{app:qualitative-repobench}\par
\noindent \hspace*{1em}\hyperref[app:qualitative-hotpotqa-counts]{\ref*{app:qualitative-hotpotqa-counts}\quad HotpotQA: Comparing Species Counts}\dotfill\pageref*{app:qualitative-hotpotqa-counts}\par

\clearpage
\section{SSP Framework Support}
\label{app:proofs}

\subsection{Definitions of the Motivation Scores}
\label{app:score-definitions}

For an $L$-layer decoder, let $H_{i,m,t}$ denote token $t$'s native hidden state after $m$ layers on request $i$. Layers are numbered $l=1,\ldots,L$ in the importance diagnostic. Anchor depths are numbered $m=0,\ldots,L-1$. The importance and similarity diagnostics use 128 and 256 PG-19 requests per model, respectively, averaged equally over 4K/8K/16K/32K contexts. Both exclude the final prompt position, which produces the first output token.

\textbf{Importance score: request-normalized token sensitivity.} For request $i$ with $N_i$ prompt tokens, a gate $g_{l,t}$ scales both the attention and MLP residual outputs of layer $l$ at position $t\in\{1,\ldots,N_i-1\}$. The final prompt token is protected. Let $\mathcal L_i$ be the mean negative log-likelihood of a fixed 32-token continuation sampled from the native model. Evaluating all gates at one, define $A_{i,l,t}=(\left.\partial\mathcal L_i/\partial g_{l,t}\right|_{g=1})^2$ and
\begin{equation}
 I_{i,l}=\frac{\sum_{t=1}^{N_i-1}A_{i,l,t}}
 {\sum_{k=1}^{L}\sum_{t=1}^{N_i-1}A_{i,k,t}},\qquad l=1,\ldots,L.
 \label{eq:ssp-layer-importance}
\end{equation}
For a nonzero denominator, $\sum_l I_{i,l}=1$. The score measures a layer's share of total sensitivity within a request. Separate token gates avoid cancellation between token gradients before squaring, while a shared request-level denominator preserves their relative contributions. This refines the scalar-gate diagnostic of POP \citep{he2026pop} for token-level analysis. It does not equate local sensitivity with the loss caused by removing an entire layer. The final layer's prefill-gate importance is zero under this protected-final-token protocol. That endpoint is not evidence that the layer is dispensable during full-model inference.

\textbf{Similarity score.} Let $H_{i,m,t}$ be the exact hidden state after $m$ layers, hence the input to the next layer. For nonzero states and each later layer input $H_{i,j,t}$, define
\begin{equation}
 \theta_{i,m,j,t}=\arccos\!\left(\operatorname{clip}\!\left[
 \frac{\langle H_{i,m,t},H_{i,j,t}\rangle}
 {\lVert H_{i,m,t}\rVert_2\lVert H_{i,j,t}\rVert_2},-1,1\right]\right).
 \label{eq:ssp-suffix-angle}
\end{equation}
For $\mathcal T_i$, a set of 1,024 approximately equally spaced positions among the first $N_i-1$ prompt tokens, our similarity score is
\begin{equation}
 S_{i,m}=\frac{1}{|\mathcal T_i|}\sum_{t\in\mathcal T_i}
 \cos\!\left(\sqrt{\frac{1}{L-1-m}
 \sum_{j=m+1}^{L-1}\theta_{i,m,j,t}^{\,2}}\right),
 \qquad m=0,\ldots,L-2.
 \label{eq:ssp-suffix-consistency}
\end{equation}
SwiftKV \citep{qiao2025swiftkv} averages cosine similarities to subsequent layer inputs. Our RMS angular aggregation gives large angular deviations more weight before taking the cosine. Equation~\plaineqref{eq:ssp-suffix-consistency} applies when at least one later layer input exists. We extend the displayed score with $S_{i,L-1}=1$ for the final-layer endpoint. For the 32-layer Llama-3.1-8B-Instruct model, the suffix comparisons use $m=0,\ldots,30$ and end at $H_{i,31,t}$. The final layer output $H_{i,32,t}$ is not included. Runtime versions vary across the model runs in Figure~\ref{fig:ssp-layerwise-motivation}.

\textbf{Token-wise reconstruction error concentration.}
\label{app:error-concentration}
We use 128 fixed-seed PG-19 test documents excluded from map training, with 4K/8K/16K/32K prefixes from each document (512 requests per model). Each of the seven models uses its evaluation POP anchor. One Native prefill per request supplies reference states and attention. No output is generated. All nonfinal tokens are evaluated, with FP32 error reductions.

For a request of length $n$ and POP anchor $m$, use zero-based suffix layers $\ell=m,\ldots,L-1$ and KV-head index $g$. POP constructs $\widehat K,\widehat V$ from $H_m$. Native supplies $K,V$. Define
\begin{align}
 D_{\ell,X}&=\frac{1}{n-1}\sum_{t=1}^{n-1}\sum_g\lVert X_{\ell tg}\rVert_2^2+\varepsilon,
 \quad X\in\{K,V\},\quad\varepsilon=10^{-12},\label{eq:concentration-normalization}\\
 d_{\ell jg}&=\frac{\lVert\widehat K_{\ell jg}-K_{\ell jg}\rVert_2^2}{D_{\ell,K}}
 +\frac{\lVert\widehat V_{\ell jg}-V_{\ell jg}\rVert_2^2}{D_{\ell,V}}.
 \label{eq:concentration-head-error}
\end{align}
Each denominator is shared across tokens and heads within a request, layer, and K/V type, excluding the final token. Keys are compared after native key normalization, where applicable, and RoPE.

Let $\mathcal Q_8$ contain the final $\min\{8,n\}$ queries. With Native attention probabilities $A_{qj}^{(\ell,h)}$, query-to-KV-head assignment $\kappa(h)$, and visible-position count $\lambda_{\ell q}$, define
\begin{equation}
 w_{\ell jg}=\max_{\substack{q\in\mathcal Q_8,\ h:\,\kappa(h)=g}}
 \lambda_{\ell q}A_{qj}^{(\ell,h)},\qquad
 e_j^{\mathrm{AW}}=\sum_{\ell=m}^{L-1}\sum_g w_{\ell jg}d_{\ell jg}.
 \label{eq:concentration-weighted-error}
\end{equation}
Attention uses Native Q/K and causal or local masks. Masked positions have zero weight. The visible count includes the query's own position when visible. This is an attention-weighted reconstruction proxy, not attention-output error. Unlike the deployed verification score, it uses the full suffix, squared discrepancies, and a sum over layers and KV heads.

For request $i$, sort its $n_i-1$ errors in descending order. With $k_i(p)=\lceil p(n_i-1)\rceil$, define
\begin{equation}
 C_i(p)=\frac{\sum_{r=1}^{k_i(p)}e_{i,(r)}^{\mathrm{AW}}}
 {\sum_{j=1}^{n_i-1}e_{ij}^{\mathrm{AW}}},\qquad
 \overline C(p)=\frac{1}{M}\sum_{i=1}^{M}C_i(p).
 \label{eq:construction-error-concentration}
\end{equation}
The ratio is defined for positive-total-error requests. Table~\ref{tab:construction-error-concentration} reports request-equal averages, not pooled errors. The top 20\% account for 82.91\%-90.84\% of weighted error. This offline concentration motivates selective computation. It does not establish downstream loss concentration or the predictive accuracy of online verification.

\begin{table}[htbp]
\centering
\caption{Cumulative share (\%) of POP's full-suffix attention-weighted normalized squared KV reconstruction error, ranked within each request and averaged equally across requests. Top-$p$ selects the highest-error fraction $p$ of eligible tokens.}
\label{tab:construction-error-concentration}
\maintablefont
\setlength{\tabcolsep}{3pt}
\renewcommand{\arraystretch}{1}
\begin{tabularx}{\linewidth}{>{\raggedright\arraybackslash}p{175pt}*{5}{Y}}
\toprule
Model & Top 10\% & Top 20\% & Top 30\% & Top 40\% & Top 50\% \\
\midrule
Llama-3.1-8B-Instruct & 85.46 & 90.84 & 93.84 & 95.82 & 97.22 \\
Llama-3.2-3B-Instruct & 79.32 & 86.06 & 90.19 & 93.08 & 95.24 \\
Qwen3-14B & 76.22 & 84.56 & 89.37 & 92.62 & 94.97 \\
Ministral-3-8B-Instruct-2512-BF16 & 74.27 & 82.91 & 88.06 & 91.61 & 94.22 \\
Qwen3-4B-Instruct-2507 & 78.13 & 86.05 & 90.57 & 93.56 & 95.68 \\
Qwen3-VL-8B-Instruct & 75.56 & 84.60 & 89.67 & 92.98 & 95.32 \\
Gemma-3-12B-it & 78.34 & 87.38 & 92.10 & 94.99 & 96.89 \\
\bottomrule
\end{tabularx}
\end{table}

\clearpage
\subsection{Threshold Structure of a Separable Routing Surrogate}
\label{app:threshold-route}

\textbf{Objective.} Fix a request distribution, evaluation protocol, and maximum supported prompt length. Let $\ell_\pi(x),\ell_{\mathrm{Native}}(x)\in[0,1]$ be normalized task losses and define the signed quality drop $d_\pi(x)=\ell_\pi(x)-\ell_{\mathrm{Native}}(x)\in[-1,1]$. This permits improvements to offset degradations, as in the reported average-score differences. The task mixture and within-task weights must match the evaluation protocol. For integrable execution cost $c_\pi(x)$ and resource use $m_\pi(x)$, define $C(\pi)=\mathbb E[c_\pi(x)]$, $R(\pi)=\mathbb E[d_\pi(x)]$, and $M(\pi)=\sup_{x\in\operatorname{supp}(\mathcal D)}m_\pi(x)$. The quality-constrained objective is
\begin{equation}
 \inf_{\pi\in\Pi} C(\pi)
 \quad\text{s.t.}\quad R(\pi)\leq\rho,\qquad M(\pi)\leq M_{\max}.
 \label{eq:ssp-constrained}
\end{equation}
This is an evaluation objective, not an optimization problem solved by coverage calibration. If degradation without compensation is desired, replace $d_\pi$ by its positive part and report that different risk explicitly. Full cache coverage fixes the number of persistent KV positions at each request length, not total memory, since saved states, drafts, and routing buffers can depend on the policy. The resource constraint therefore remains unless separately verified.

\textbf{Separable surrogate.} The following result concerns a two-action surrogate with additive per-unit losses, fixed unit weights, and no coupling constraints between decisions. It does not assume that ACSSP's request-level loss decomposes this way. Let $\alpha(z)\in[0,1]$ be the probability of choosing $A$ from evidence $z$. Assume all such measurable policies are allowed after resource feasibility is separately established. Let $\delta_A(z),\delta_C(z)$ be integrable conditional expected losses of the two actions, independent of other route choices, and define
\[
 R_s(\alpha)=\mathbb E[\delta_C(Z)+\alpha(Z)\Delta(Z)],\qquad
 C_s(\alpha)=\mathbb E[c_C-\alpha(Z)k],
\]
where $\Delta=\delta_A-\delta_C$ and $c_A<c_C$ are constant action costs, with $k=c_C-c_A>0$.

\begin{proposition}[Threshold structure of a separable relaxation]
\label{prop:threshold-route}
For $\lambda\geq0$, the relaxation $\mathcal L_s(\alpha,\lambda)=C_s(\alpha)+\lambda(R_s(\alpha)-\rho)$ is minimized by
\begin{equation}
 \alpha_\lambda(z)=
 \begin{cases}
 1,&\lambda\Delta(z)<k,\\
 0,&\lambda\Delta(z)>k,\\
 \text{any value in }[0,1],&\lambda\Delta(z)=k.
 \end{cases}
 \label{eq:threshold-lagrangian}
\end{equation}
If $\Delta(z)=h(s(z))$ for a measurable nondecreasing $h$, strict acceptance and rejection are ordered by the scalar score, with arbitrary randomization on the indifference set. This set may span a score interval. If such a minimizer also satisfies $R_s(\alpha_\lambda)\leq\rho$ and $\lambda(R_s(\alpha_\lambda)-\rho)=0$, it solves the constrained surrogate $\min_\alpha C_s(\alpha)$ subject to $R_s(\alpha)\leq\rho$.
\end{proposition}

\textbf{Proof.} Expanding the relaxation gives
\begin{equation}
 \mathcal L_s(\alpha,\lambda)
 =c_C+\lambda(\mathbb E[\delta_C(Z)]-\rho)
   +\mathbb E[\alpha(Z)(\lambda\Delta(Z)-k)].
 \label{eq:lagrangian-pointwise}
\end{equation}
The policy class permits independent measurable choices at each evidence value. Minimizing the affine integrand over $[0,1]$ gives Equation~\plaineqref{eq:threshold-lagrangian}. The resulting rule is measurable. At $\lambda=0$, it chooses $A$ everywhere. For $\lambda>0$, monotonicity of $h$ orders the strict sublevel and superlevel sets. Ties permit mixing. For any risk-feasible $\alpha$, feasibility, complementary slackness, and global minimization of the relaxation over all policies give
\[
 C_s(\alpha_\lambda)=\mathcal L_s(\alpha_\lambda,\lambda)
 \leq\mathcal L_s(\alpha,\lambda)\leq C_s(\alpha).
\]
This proves the conditional constrained-optimality claim. \hfill$\square$

An active constraint alone does not establish the existence of a suitable multiplier or a deterministic threshold solution. For example, with constant evidence, $c_A=0$, $c_C=1$, $\delta_A=1$, $\delta_C=0$, and $\rho=1/2$, the constrained optimum mixes the two routes equally. Strong duality with attained primal and dual optima is one way to obtain a supporting multiplier. We do not assert these conditions for the coupled SSP problem.

\textbf{Conditional comparative statics.} At fixed $\Delta$ and $\lambda>0$, increasing $k$ expands the acceptance region. At fixed $\Delta$ and $k$, increasing $\lambda$ contracts it. These are weak set inclusions, not necessarily strict threshold changes. Under a fixed quality budget, the supporting multiplier and conditional losses can change with context length, so no monotonic length-threshold relation follows. Coverage calibration controls an acceptance fraction. It neither identifies a quality budget or multiplier nor establishes the required loss monotonicity. Length-specific thresholds must be assessed through the complete request-level policy.

\clearpage
\subsection{KV Construction Boundaries}
\label{app:contents-2}

Theorem~\ref{thm:proposal-boundary} uses a fixed target shape by conditioning on prompt length and, for token-level reconstruction, the unit index. The same argument applies to a declared finite padding and masking convention. All expectations below use this conditional population. Bounds can be averaged over length or unit strata when the resulting quantities are integrable. We use the ordinary Frobenius norm. Relative KV error and attention-output error are different objectives.

\textbf{Full construction-error decomposition.} Define the conditional mean $\mu_m(U_m)=\mathbb E[Y_m\mid U_m]$. The full form of Equation~\plaineqref{eq:ssp-capacity-floor} is
\begin{equation}
\begin{aligned}
 \underbrace{\inf_{g\in\mathcal G}\mathbb E\lVert Y_m-g(U_m)\rVert_F^2}_{\mathcal E_{\mathcal G}^\star(m)}
 &=\underbrace{\mathbb E\,\mathrm{tr}[\mathrm{Var}(Y_m\mid U_m)]}_{\mathcal E_{\mathrm{info}}(m)}\\
 &\quad+\underbrace{\inf_{g\in\mathcal G}\mathbb E\lVert\mu_m(U_m)-g(U_m)\rVert_F^2}_{\mathcal E_{\mathrm{cap}}(\mathcal G,m)}.
\end{aligned}
\label{eq:ssp-capacity-floor-full}
\end{equation}
Here, $\mathrm{Var}(Y_m\mid U_m)$ is the conditional covariance of the vectorized target, and $\mathrm{tr}$ denotes its trace.

\textbf{Proof of the decomposition.} Suppress $m$ and let $\mu(U)=\mathbb E[Y\mid U]$. Square integrability makes $\mu(U)$ the $L_2$ orthogonal projection of $Y$ onto the space of $\sigma(U)$-measurable random matrices. For any $g\in\mathcal G$, the cross term vanishes by the tower property:
\begin{equation}
 \mathbb E\langle Y-\mu(U),\mu(U)-g(U)\rangle_F
 =\mathbb E\langle\mathbb E[Y-\mu(U)\mid U],\mu(U)-g(U)\rangle_F=0.
\end{equation}
Expanding the square therefore gives
\begin{equation}
 \mathbb E\|Y-g(U)\|_F^2
 =\mathbb E\|Y-\mu(U)\|_F^2+\mathbb E\|\mu(U)-g(U)\|_F^2.
 \label{eq:proposal-pythagorean}
\end{equation}
Writing $y=\operatorname{vec}(Y)$, the trace of its conditional covariance equals $\mathbb E[\|Y-\mu(U)\|_F^2\mid U]$. Taking expectations identifies the first term as $\mathcal E_{\mathrm{info}}$. It is independent of $g$, so taking the infimum over $\mathcal G$ proves Equation~\plaineqref{eq:ssp-capacity-floor}. Nonnegativity of the second term gives the lower bound. The optimal value equals the information floor precisely when $\mu(U)$ belongs to the $L_2$ closure of $\{g(U):g\in\mathcal G\}$. A minimizing constructor need not exist.

\textbf{Proof of the conditional upper bound.} Define $\|Z\|_{L_2(F)}=(\mathbb E\|Z\|_F^2)^{1/2}$. For the feasible $g$ and $\psi$ in the theorem, Minkowski's inequality and the assumed Lipschitz property give
\begin{align}
 (\mathcal E_{\mathcal G}^\star)^{1/2}
 &\leq\|f(H)-g(U)\|_{L_2(F)}\nonumber\\
 &\leq\|f(H)-f(\psi(U))\|_{L_2(F)}
       +\|f(\psi(U))-g(U)\|_{L_2(F)}\nonumber\\
 &\leq L_f\|H-\psi(U)\|_{L_2(F)}+\varepsilon_{\mathcal G}
 \leq L_f\varepsilon_U+\varepsilon_{\mathcal G}.
 \label{eq:proposal-upper}
\end{align}
Squaring and combining with the lower bound proves Equation~\plaineqref{eq:proposal-boundary-sandwich}. The Lipschitz inequality must hold for the native and reconstructed states involved. For token-row targets, $f$ still acts on the full prompt state $H$. The upper bound requires $\psi(U)$ to reconstruct that state, not merely the observed row. No orthogonality between these two residuals is assumed, so their root-mean-square errors add. \hfill$\square$

\textbf{Interpretation.} The information floor is zero exactly when $Y$ is determined by $U$ almost surely. Restricting a constructor to one hidden-state row does not by itself prove a positive floor, since that row might already identify the target on the relevant population. Limited linear or low-rank capacity can still cause error when this floor is zero. The upper bound requires the declared reconstruction and approximation errors. It does not supply numerical values for them or a downstream quality guarantee.
\clearpage
\subsection{Evidence-Based Verification Boundaries}
\label{app:contents-3}

\textbf{Full Bayes-error expression.} For $s\in\{0,1\}$, let $\nu_s=\Pr(S=s)>0$ be the class prior and $P_s=\mathcal L(Z\mid S=s)$ the conditional evidence distribution. For a measure $\mu$ dominating $P_0,P_1$, let $p_s=dP_s/d\mu$ denote the corresponding densities. The full form of Equation~\plaineqref{eq:evidence-bayes-error} is
\begin{equation}
 \epsilon_Z^\star:=\inf_{f_{\mathrm{ver}}}\Pr[f_{\mathrm{ver}}(Z)\neq S]
 =\int\min\{\nu_0p_0(z),\nu_1p_1(z)\}\,d\mu(z).
 \label{eq:evidence-bayes-error-full}
\end{equation}

\textbf{Proof of the Bayes boundary.} Let $A=\{z:f_{\mathrm{ver}}(z)=1\}$. Conditioning on $S$ gives
\begin{equation}
 R_{\mathrm{ver}}(f_{\mathrm{ver}})=\int\!\left[\nu_0p_0(z)\mathbf1_A(z)
 +\nu_1p_1(z)\mathbf1_{A^c}(z)\right]d\mu(z).
\end{equation}
The measurable set $A^\star=\{z:\nu_1p_1(z)\geq\nu_0p_0(z)\}$ minimizes the integrand pointwise, proving Equation~\plaineqref{eq:evidence-bayes-error}. With equal priors, $\min(a,b)=(a+b-|a-b|)/2$ and $\int p_s\,d\mu=1$ yield
\begin{equation}
 \epsilon_Z^\star=\tfrac12\!\int\min(p_0,p_1)\,d\mu
 =\tfrac12\left(1-\tfrac12\!\int|p_0-p_1|\,d\mu\right)
 =\tfrac12(1-\mathrm{TV}(P_0,P_1)).
\end{equation}

\textbf{Proof of the ERM bound.} Work on the event where $\sup_{f_{\mathrm{ver}}\in\mathcal V}|R_{\mathrm{ver}}(f_{\mathrm{ver}})-\widehat R_{\mathrm{ver}}(f_{\mathrm{ver}})|\leq\Gamma_n$. For any $\eta>0$, select $f_{\mathrm{ver},\eta}$ with population error at most $\inf_{f_{\mathrm{ver}}\in\mathcal V}R_{\mathrm{ver}}(f_{\mathrm{ver}})+\eta$. Empirical optimality gives
\begin{align}
 R_{\mathrm{ver}}(\widehat{f}_{\mathrm{ver}})
 &\leq\widehat R_{\mathrm{ver}}(\widehat{f}_{\mathrm{ver}})+\Gamma_n
 \leq\widehat R_{\mathrm{ver}}(f_{\mathrm{ver},\eta})+\Gamma_n\nonumber\\
 &\leq R_{\mathrm{ver}}(f_{\mathrm{ver},\eta})+2\Gamma_n
 \leq\epsilon_Z^\star+\epsilon_{\mathrm{app}}(\mathcal V,Z)+\eta+2\Gamma_n.
\end{align}
Let $\eta\downarrow0$. The event has probability at least $1-\delta$, and the lower bound follows because $\widehat{f}_{\mathrm{ver}}$ is a measurable verifier. This proves Theorem~\ref{thm:evidence-boundary}. \hfill$\square$

\textbf{A finite verifier family.} For a nonempty finite class fixed independently of $n$ i.i.d. labeled instances, Hoeffding's inequality and a union bound give
\begin{equation}
 \Pr\!\left(\sup_{f_{\mathrm{ver}}\in\mathcal V}|R_{\mathrm{ver}}(f_{\mathrm{ver}})-\widehat R_{\mathrm{ver}}(f_{\mathrm{ver}})|>t\right)
 \leq2|\mathcal V|e^{-2nt^2}.
\end{equation}
Setting the right side to $\delta$ gives $\Gamma_n=\sqrt{\log(2|\mathcal V|/\delta)/(2n)}$. The finite-class claim requires a predeclared collection of rules or thresholds. A class chosen from the same labels requires its selection to be included in the analysis. The general theorem instead permits any valid simultaneous deviation bound for the declared class.

\textbf{Monotonicity of the identifiability floor under evidence refinement.} The identifiability floor is a property of the evidence distribution, which makes it monotone in the evidence itself.
\begin{proposition}[Refinement cannot raise the identifiability floor]
\label{prop:evidence-refinement}
For the same adequacy label $S$ and population, let $Z'$ refine $Z$, so that $\sigma(Z)\subseteq\sigma(Z')$. Then $\epsilon_{Z'}^\star\leq\epsilon_{Z}^\star$.
\end{proposition}
\textbf{Proof.} Every verifier measurable with respect to $\sigma(Z)$ is measurable with respect to $\sigma(Z')$, so the feasible set whose infimum defines $\epsilon_Z^\star$ in Equation~\plaineqref{eq:evidence-bayes-error} is contained in the feasible set defining $\epsilon_{Z'}^\star$. Taking infima over a larger set cannot increase the value. \hfill$\square$

The proposition concerns the evidence, not the statistic computed from it. Discarding information cannot lower the optimal verification error, while a lossy summary of finer evidence need not improve. ACSSP scores each (layer, query, head) pair and reduces the window with a maximum, and even for nested raw windows, the larger-window maximum need not determine the smaller-window maximum. At a fixed constructor and preprocessing, retaining all existing observations while widening $W$ or adding native verification layers refines the raw evidence. The deployed scalar's ranking quality has no monotonicity guarantee, and thresholds must be recalibrated when the configuration changes.

\textbf{Evidence and verification scores.} The bounds apply to the declared evidence interface $Z$. For a fixed measurable assessment $T=f_{\mathrm{ver}}(Z)$, $\sigma(T)\subseteq\sigma(Z)$, so $\epsilon_Z^\star\leq\epsilon_T^\star$. Routing may use both $Z$ and $T$ without gaining information beyond $Z$. Routing restricted to $T$ may lose information. In ACSSP, native tensors and draft discrepancies supply evidence, which is summarized by the verification score $s_j$. The counterexample in Appendix~\ref{app:attention-sensitivity} concerns this score, not the full native tensors from the verification band.

\textbf{Sampling and calibration.} Fit the constructor and any evidence representation independently of verifier-validation data, or analyze the entire data-dependent pipeline. Sampling one declared token per independent request from $\mathcal Q_g$ gives independent decision instances. Alternatively, a bounded request-average token loss permits request-level concentration. Its sample size is the number of requests, not tokens. Moreover, symmetric classification error does not encode the different quality and cost consequences of false acceptance and false rejection.

\clearpage
\section{ACSSP Method Support}
\label{app:acssp-support}

\subsection{Low-Rank Residual KV Map Capacity}
\label{app:map-capacity}

\begin{proposition}[Exact reduced-rank ACSSP constructor floor]
\label{prop:rank-floor}
Stack normalized token-anchor features as $X\in\mathbb R^{N\times d}$ and the native targets of one layer's K or V projection (all KV heads together) as $Y\in\mathbb R^{N\times q}$ on a fixed diagnostic sample. Key targets are before RoPE. Ordinary orthogonal RoPE preserves their row-wise error, whereas scaled positional transforms require their own metric. Let $B_0$ be the frozen native projection, $E_0=Y-XB_0$, and $P_X=XX^\dagger$. For low-rank residual KV maps $X(B_0+D)$ with $\mathrm{rank}(D)\leq r$, the empirical squared-error optimum is
\begin{equation}
 \mathcal E_{\mathrm{map},r}^{\star}
 =\lVert(I-P_X)E_0\rVert_F^2+\sum_{j>r}\sigma_j^2(P_XE_0).
 \label{eq:rank-floor}
\end{equation}
Moreover, the best unrestricted linear map, the low-rank residual KV map with correction rank at most $r$, and the frozen original projection obey
\begin{equation}
 \underbrace{\lVert(I-P_X)Y\rVert_F^2}_{\mathcal E_{\mathrm{distill}}^\star}
 \leq \mathcal E_{\mathrm{map},r}^{\star}
 \leq \underbrace{\lVert Y-XB_0\rVert_F^2}_{\mathcal E_{\mathrm{orig}}}.
 \label{eq:constructor-hierarchy}
\end{equation}
The identity sums over independently parameterized layer/type maps with fixed features and targets. It does not impose a separate rank budget per head when factors are shared across heads.
\end{proposition}

\textbf{Proof of Proposition~\ref{prop:rank-floor}.} For any $D$ with $\mathrm{rank}(D)\leq r$, orthogonal projection onto $\mathrm{col}(X)$ gives
\begin{align}
 \lVert Y-X(B_0+D)\rVert_F^2
 &=\lVert E_0-XD\rVert_F^2 \nonumber\\
 &=\lVert(I-P_X)E_0\rVert_F^2+\lVert P_XE_0-XD\rVert_F^2. \label{eq:rank-proof-orthogonal}
\end{align}
The two terms are orthogonal because $(I-P_X)E_0\in\mathrm{col}(X)^\perp$ and both $P_XE_0$ and $XD$ lie in $\mathrm{col}(X)$. The set $\{XD:\mathrm{rank}(D)\leq r\}$ equals the set of rank-at-most-$r$ matrices whose columns lie in $\mathrm{col}(X)$. The forward inclusion is immediate, while any such $Q$ satisfies $Q=XX^\dagger Q=X(X^\dagger Q)$ and $\mathrm{rank}(X^\dagger Q)\leq\mathrm{rank}(Q)\leq r$. Because $P_XE_0$ already lies in $\mathrm{col}(X)$, the Eckart-Young-Mirsky theorem applied to the second term yields $\sum_{j>r}\sigma_j^2(P_XE_0)$ and proves Equation~\plaineqref{eq:rank-floor}.

For unrestricted linear distillation, least squares gives
\begin{equation}
 \min_B\lVert Y-XB\rVert_F^2=\lVert(I-P_X)Y\rVert_F^2=\lVert(I-P_X)E_0\rVert_F^2,
\end{equation}
where the final equality uses $(I-P_X)XB_0=0$. Moreover,
\begin{equation}
 \lVert E_0\rVert_F^2=\lVert(I-P_X)E_0\rVert_F^2+\sum_{j\geq1}\sigma_j^2(P_XE_0).
\end{equation}
The rank-$r$ spectral tail is nonnegative and no larger than the full spectral sum, proving both inequalities in Equation~\plaineqref{eq:constructor-hierarchy}. A truncated SVD of $P_XE_0$ has columns in $\mathrm{col}(X)$ and is attained by $D=X^\dagger(P_XE_0)_r$, whose rank is at most $r$. Independent layer/type minima can therefore be summed. \hfill$\square$

This is a fixed-sample least-squares capacity result, not the optimum of trajectory KL training in Equation~\plaineqref{eq:map-objective}. The feature-span residual is a restriction of linear prediction, not an estimate of $\mathcal E_{\mathrm{info}}$. Increasing rank cannot worsen this optimum at fixed features, but does not guarantee better generalization or latency. Conservative-map features depend on the routing policy. A comparison must hold those features fixed to invoke the identity.

\textbf{Instantiating the constructor floor.} Table~\ref{tab:rank-instantiation} evaluates the reduced-rank least-squares oracle on 32 distinct PG-19 test documents excluded from map training, with eight each at 4K/8K/16K/32K tokens, with 512 approximately equally spaced nonfinal positions per document (16,384 rows). We save exact Native states at anchors $m_{16}$ and $m_{20}$ and the inputs to their suffix layers. The $m_{20}$ features are not hybrid continuation states. Each target layer's frozen normalization is applied to both its anchor features and Native inputs. States and normalization use BF16. Linear projections and the oracle decomposition use FP64, with keys measured before RoPE. Squared errors are summed across suffix layers and K/V projections and divided by the corresponding total Native target squared norm.

\begin{figure}[htbp]
\centering
\includegraphics[width=1\linewidth]{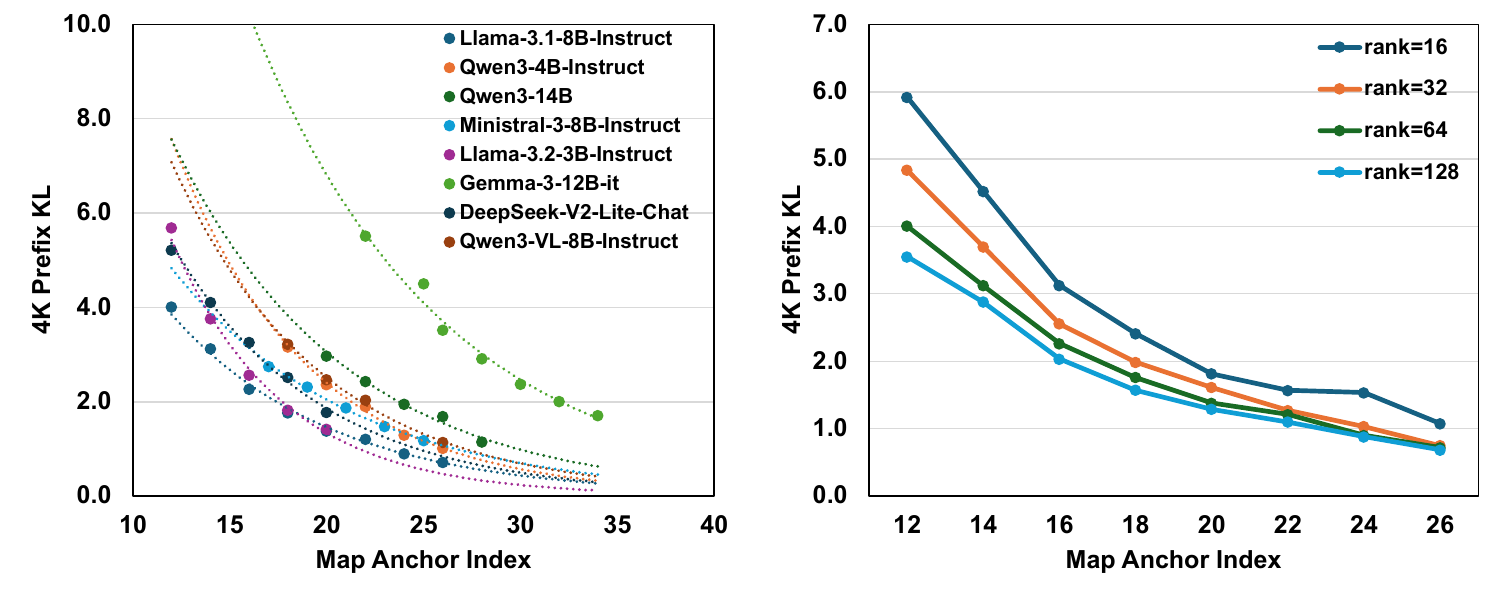}
\caption{Final-50 4K-prefix KL (units of $10^{-3}$) against map anchor depth.
\textbf{Left:} rank-64 maps for the eight
model families. \textbf{Right:} the Llama-3.1-8B-Instruct rank sweep at ranks
$16/32/64/128$ over anchors $m_{12}$-$m_{26}$. Within each family and at each
rank the statistic falls monotonically as the anchor deepens, and the
improvement from additional rank shrinks with depth. This is a late-training
trajectory diagnostic, not a measurement of KV reconstruction error or a
consequence of the capacity bound in Equation~\plaineqref{eq:rank-floor}. In the legend, Qwen3-4B-Instruct and Ministral-3-8B-Instruct denote Qwen3-4B-Instruct-2507 and Ministral-3-8B-Instruct-2512-BF16, respectively.}
\label{fig:map-kl}
\end{figure}

At each fixed anchor, increasing rank reduces the spectral tail while leaving the feature-span residual unchanged. From rank 16 to 128, the normalized optimum falls from 0.089645 to 0.052313 at $m_{16}$ and from 0.060927 to 0.035309 at $m_{20}$. These values characterize attainable KV reconstruction on the fixed sample, not the KV errors of the KL-trained checkpoints. The oracle is fitted to the diagnostic sample itself, so it is neither a held-out generalization guarantee nor an estimate of the information floor. Actual training behavior is assessed separately by the trajectory KL diagnostic in Figure~\ref{fig:map-kl}. Lower KV least-squares optima do not imply lower trained-model KL.

\begin{table}[htbp]
\centering
\caption{Llama-3.1-8B-Instruct reduced-rank KV capacity on a fixed diagnostic sample. All entries are normalized squared errors. The rank-independent feature-span residuals are 0.025179 ($m_{16}$) and 0.016961 ($m_{20}$). The corresponding frozen-projection errors are 0.269446 and 0.214499. The optimum equals the residual plus the spectral tail, up to rounding.}
\label{tab:rank-instantiation}
\maintablefont
\setlength{\tabcolsep}{6pt}
\renewcommand{\arraystretch}{1}
\begin{tabularx}{\linewidth}{l*{4}{Y}}
\toprule
 & \multicolumn{2}{c}{Anchor $m_{16}$} & \multicolumn{2}{c}{Anchor $m_{20}$} \\
\cmidrule(lr){2-3}\cmidrule(lr){4-5}
$r$ & $\mathcal E^\star_{\mathrm{map},r}$ & Spectral tail & $\mathcal E^\star_{\mathrm{map},r}$ & Spectral tail \\
\midrule
$16$ & 0.089645 & 0.064465 & 0.060927 & 0.043966 \\
$32$ & 0.075597 & 0.050418 & 0.051237 & 0.034276 \\
$64$ & 0.063711 & 0.038531 & 0.043050 & 0.026089 \\
$128$ & 0.052313 & 0.027134 & 0.035309 & 0.018348 \\
\bottomrule
\end{tabularx}
\end{table}

\textbf{Late-training trajectory agreement.} Figure~\ref{fig:map-kl} reports mean trajectory KL on 4K prefixes over the final 50 training updates, with sample SD across updates, in units of $10^{-3}$. On Llama-3.1-8B-Instruct at rank 64, it decreases from $4.008\pm1.812$ at $m_{12}$ to $0.718\pm0.277$ at $m_{26}$. Raising rank from 16 to 128 lowers it at every evaluated anchor. At $m_{12}$ it falls from $5.920\pm2.673$ to $3.551\pm1.584$. Gains from additional rank shrink with depth. At each family's deepest anchor, rank-64 KL lies between 0.72 and 1.71. These results show how anchor depth and residual capacity affect training-time agreement. They are distinct from the sample-fitted KV oracle and downstream task quality.

\clearpage
\subsection{Attention Sensitivity and Verification Limitations}
\label{app:attention-sensitivity}

For a fixed query $q$, let $z_i=q^\top k_i/\sqrt{d_h}$, $\alpha=\operatorname{softmax}(z)$, and $o=\sum_i \alpha_i v_i$. Perturb only row $j$ in directions $(\delta k_j,\delta v_j)$, holding the query and other rows fixed. Since $\delta z_j=q^\top\delta k_j/\sqrt{d_h}$, the softmax derivative gives $\delta \alpha_i=\alpha_i(\mathbf1\{i=j\}-\alpha_j)\delta z_j$. Substitution into $\delta o=\sum_i\delta \alpha_i v_i+\alpha_j\delta v_j$ yields
\begin{equation}
 \delta o=\alpha_j\delta v_j+
 \alpha_j\frac{q^\top\delta k_j}{\sqrt{d_h}}(v_j-o).
 \label{eq:ssp-attention-first-order}
\end{equation}
For finite inputs, $o(t)=o(0)+t\delta o+O(t^2)$ as $t\to0$. Thus both first-order effects contain $\alpha_j$, motivating attention weighting. Key sensitivity also depends on error direction, query norm, and value spread. The verification score retains normalized error magnitudes and $\alpha_j$. Its RMS normalization and visible-length scaling are design choices, not a finite-error bound.

\begin{proposition}[Information lost by the verification score]
\label{prop:verification-impossibility}
There exist a bounded native cache and two draft KV rows with the same scalar verification score in Equation~\plaineqref{eq:verification-score}, but different effects on a future query. Consequently, no rule based only on this scalar can universally determine future-query adequacy.
\end{proposition}

\textbf{Proof.} In dimension $d\geq2$, take orthonormal $u,w$, a finite nonzero key $k_0$, and bounded $v_1\neq v_2$. Let both native keys equal $k_0$ and let the two drafts change only the first key to $k_0+tw$ or $k_0+tu$, with finite $t\neq0$. Values remain unchanged. Their key-error norms, native attention weights, RMS denominators, and visible-length factors coincide for every verification query. Their scalar scores therefore coincide. For $q_\star=u$, the first draft leaves both logits equal and produces $o_0=(v_1+v_2)/2$. The second produces
\begin{equation}
 o_1=\sigma(t/\sqrt d)v_1+[1-\sigma(t/\sqrt d)]v_2,
 \qquad o_1-o_0=[\sigma(t/\sqrt d)-1/2](v_1-v_2)\neq0,
\end{equation}
where $\sigma$ is the logistic function. A tolerance between zero and $\|o_1-o_0\|$ assigns opposite labels to identical scores. On a balanced population supported on this pair, a verifier observing only this scalar score has Bayes error $1/2$. \hfill$\square$

The counterexample concerns information discarded by the score over permitted drafts. It is not an error lower bound for a particular fitted ACSSP map on its deployment distribution. Finite multi-row errors and changes to later queries also fall outside the one-row derivative. Transfer of the score to unobserved suffix layers and the combined routes are therefore assessed only through request-level experiments.

Adding verification layers delays exit for every token, while adding query rows increases verification overhead without adding native depth. Neither change guarantees monotonic improvement of the deployed score (Appendix~\ref{app:contents-3}).

\clearpage
\subsection{Execution Cost and Design Trade-offs}
\label{app:acssp-cost}\label{app:design-implications}

We account for ACSSP's work by partitioning its execution at $v$ and $c$. Let $n_A=|\mathcal I_A|$, $n_C=|\mathcal I_C|$, and $n_A+n_C=n-1$. Let $\mathcal P=\{1,\ldots,n\}$ and $\mathcal Q_C=\mathcal I_C\cup\{n\}$. Denote by $\mathsf B_\ell(\mathcal Q,n)$ the cost of target layer $\ell$ for active query positions $\mathcal Q$ with $n$ cache positions and the model's attention mask, and by $\mathsf M_\ell^A(s)$ and $\mathsf M_\ell^C(s)$ the aggressive and conservative map costs for $s$ rows. In an additive cost model, excluding cache writes common to both methods,
\begin{align}
 C_{\mathrm{ACSSP}}(x)&=\sum_{\ell<v}\mathsf B_\ell(\mathcal P,n)+C_{\mathrm{ver}}(x)+C_{\mathrm{route}}(x) \nonumber\\
 &\quad+\sum_{\ell=v}^{c-1}\!\left[\mathsf B_\ell(\mathcal Q_C,n)+\mathsf M_\ell^A(n_A)\right] \nonumber\\
 &\quad+\sum_{\ell=c}^{L-1}\!\left[\mathsf B_\ell(\{n\},n)+\mathsf M_\ell^A(n_A)+\mathsf M_\ell^C(n_C)\right].
 \label{eq:acssp-cost}
\end{align}

\textbf{Derivation by execution interval.} Before $v$, every token executes the target layers, producing exact native states and KVs. Verification overhead $C_{\mathrm{ver}}$ adds aggressive draft KVs within $[a,v)$, $O((v-a)Wn)$ selected-query attention interactions, and error reductions. Native KVs support execution within the verification band and scoring before routing. After routing, aggressive rows replace their native KVs in $[a,v)$ with the already computed drafts. Conservative rows and the final token retain native KVs in the verification band. This replacement does not recompute or change the saved exact states $H_v$, but it changes the cache consumed by subsequent decoding. Route construction, replacement of KV entries in the verification band (including additional writes and data movement), saved-state handling, and active-row gather/scatter enter $C_{\mathrm{route}}$. Construction of drafts within the verification band is charged only to $C_{\mathrm{ver}}$, so reusing these drafts adds no second mapping charge. In $[v,c)$, the $n_C$ conservative tokens and final token execute target layers, while the other $n_A$ rows use aggressive maps. Beyond $c$, only the final token executes target layers. Both exited sets obtain their missing rows from their respective maps. For layers at or beyond $v$, the token sets partition the prompt, so each required KV row is supplied once by target execution or the selected map. Within the verification band, both native and draft rows are computed, with construction and replacement charged as above. Summing these operations gives Equation~\plaineqref{eq:acssp-cost} without prefix replay.

\textbf{Break-even condition.} Native costs $\sum_{\ell=0}^{L-1}\mathsf B_\ell(\mathcal P,n)$ under the same accounting. Define the avoided target-layer work
\begin{align}
 D(x)&=\sum_{\ell=v}^{c-1}\!\left[\mathsf B_\ell(\mathcal P,n)-\mathsf B_\ell(\mathcal Q_C,n)\right]\nonumber\\
 &\quad+\sum_{\ell=c}^{L-1}\!\left[\mathsf B_\ell(\mathcal P,n)-\mathsf B_\ell(\{n\},n)\right],
 \label{eq:acssp-avoided-work}
\end{align}
and let $O(x)$ be $C_{\mathrm{ver}}+C_{\mathrm{route}}$ plus all mapping terms in Equation~\plaineqref{eq:acssp-cost}. Subtracting the two costs cancels the shared prefix and gives $C_{\mathrm{Native}}(x)-C_{\mathrm{ACSSP}}(x)=D(x)-O(x)$. Hence ACSSP saves cost in this model exactly when $D(x)>O(x)$. The common prefix is paid once by both methods. Reuse prevents paying for it again, rather than making execution within the verification band free.

\textbf{Length scaling in a work surrogate.} Fix the model, anchors, rank $r$, verification query window $W$, and aggressive fraction $p=n_A/(n-1)$ for $n>1$. To examine scaling, replace position-dependent costs by a count-based surrogate with $q=|\mathcal Q|$: $\widetilde{\mathsf B}_\ell(q,n)=qn\beta_\ell+q\mu_\ell$, with nonnegative coefficients for attention interactions and per-row projections/feed-forward work. This idealization holds the effective interaction cost fixed. Causal positions, sparse or local attention, and kernel shapes can change it. The surrogate avoided work is
\begin{equation}
 \widetilde D(n)=(n-1)(n\beta_1+\mu_1)
                  +p(n-1)(n\beta_2+\mu_2),
 \label{eq:avoided-work-scaling}
\end{equation}
where subscript 1 sums over $[c,L)$ and subscript 2 over $[v,c)$. Both terms can contribute quadratically. Writing $\beta_{\mathrm{eff}}=\beta_1+p\beta_2$ and $u=\mu_1+p\mu_2$ gives $\widetilde D(n)=\beta_{\mathrm{eff}}n^2+(u-\beta_{\mathrm{eff}})n-u$. At $p=0$, conservative exit still contributes $\beta_1$ to the quadratic coefficient. Only the additional avoided native work relative to an all-conservative assignment with the same verification band,
\[
 \widetilde D_{\mathrm{adaptive}}(n)=p(n-1)(n\beta_2+\mu_2),
\]
vanishes with $p$. Its net benefit must also subtract the difference in mapping, routing, and data-movement costs between the assignments.

For fixed dimensions and evidence budget, suppose the surrogate's complete additional overhead satisfies $0\leq\widetilde O(n)\leq\kappa n+\kappa_0$ with $\kappa,\kappa_0\geq0$. This is an explicit assumption covering full base projections, low-rank residual corrections, verification scoring, routing, saved-state handling, replacement of KV entries in the verification band, and data movement. Then
\begin{equation}
 \widetilde D(n)-\widetilde O(n)
 \geq \beta_{\mathrm{eff}}n^2+(u-\beta_{\mathrm{eff}}-\kappa)n-(u+\kappa_0).
 \label{eq:overhead-scaling}
\end{equation}
A positive right side is sufficient for savings in this surrogate. A nonpositive value does not establish a loss. If $\beta_{\mathrm{eff}}>0$ and these coefficients remain fixed, the lower bound is eventually positive. The linear coefficient has no prescribed sign, and this argument supplies neither a measured hardware break-even length nor a universal speedup curve. When $p$ or other effective coefficients vary by length, the bound must be evaluated with those length-dependent values rather than one fixed polynomial.

\textbf{Observed length signature.} Across all seven ACSSP-B profiles, mean TTFT speedup is higher at 128K than at 2K. The ACSSP$-$POP margin is negative at 2K except on Llama-3.1-8B-Instruct, but positive at both 32K and 128K on six of seven models. Gemma-3-12B-it remains below POP. Qwen3-VL-8B-Instruct grows from $1.210\times$ at 2K to $1.441\times$ at 128K and exceeds POP from 8K onward, while the Qwen3-4B-Instruct-2507, Ministral-3-8B-Instruct-2512-BF16, and Llama-3.2-3B-Instruct results also exceed POP at 32K and 128K. Gemma-3-12B-it at 2K ($0.989\times$) is the only sub-unit ACSSP-B cell, consistent with an overhead-dominated short-context regime. These observations are consistent with length-dependent amortization of overhead but do not identify a break-even length or validate the surrogate coefficients. The additive model omits kernel efficiency, fusion, and memory traffic, as the next paragraph makes explicit.

\textbf{Connection to measured latency.} This decomposition specifies work and overhead, not a hardware-independent speedup. Layer and map costs depend on active shapes, kernels, and memory traffic. Fusion or overlap can invalidate a sum of separately timed components. End-to-end timing must include all cache writes, saved states, mapping, scoring, compaction, and data movement, with shared costs restored. Persistent KV length remains $n$, and temporary memory must be assessed separately. A larger exited-token fraction therefore need not produce a proportional latency reduction.

Relative to an all-conservative assignment with the same verification band, aggressive exits avoid native continuation only in $[v,c)$. At $v=c$, routing selects constructors but saves no native continuation depth against that assignment. Increasing $\tau_s$ enlarges the aggressive set for fixed scores, but neither task quality nor shape-dependent latency must vary monotonically. The anchors, threshold, and evidence budget must therefore be assessed jointly. Comparisons with a fixed-depth method that has no verification band must also include the extra verification overhead.

\clearpage
\section{Supplementary Experiments}
\label{app:extended-evaluation}

\subsection{Models, Data, and Metrics}
\label{app:quality-protocol}

\textbf{Models and baselines.} We evaluate Llama-3.1-8B-Instruct, Qwen3-14B, Qwen3-4B-Instruct-2507, Qwen3-VL-8B-Instruct, Ministral-3-8B-Instruct-2512-BF16, Llama-3.2-3B-Instruct, and Gemma-3-12B-it. Qwen3-VL-8B-Instruct uses text-only prompts, and Qwen3-14B thinking is disabled. POP retains 22 layers for Llama-3.1-8B-Instruct, 19 for Llama-3.2-3B-Instruct, 27 for Qwen3-14B, 23 for Ministral-3-8B-Instruct-2512-BF16, 24 for Qwen3-4B-Instruct-2507, and 26 for Qwen3-VL-8B-Instruct. Prompts, decoding, and scoring are matched within each model. The checkpoint revisions for Llama-3.2-3B-Instruct and Qwen3-VL-8B-Instruct are \path{e443548a5da3c59ed14484f4bf4a3c61cccd7cab} and \path{0c351dd01ed87e9c1b53cbc748cba10e6187ff3b}, respectively.

\textbf{Distilled-checkpoint baseline.} We evaluate SwiftKV \citep{qiao2025swiftkv} using its released distilled SingleInputKV weights based on Llama-3.1-8B-Instruct, without AcrossKV. SwiftKV distills affected QKV projections and uses a fixed prefill depth. Reproducing its distillation and evaluating it across multiple model families is difficult within our experimental resources, so this comparison uses the released checkpoint on Llama-3.1-8B-Instruct, included in the main results. It is not a comparison under matched adaptation budgets. Table~\ref{tab:all-model-profile-quality} includes its seven-task quality scores. On HotpotQA it achieves 56.06 F1 and $1.867\times$ TTFT speedup against its matched Native control. Table~\ref{tab:ruler-quality} gives its RULER QA$_2$ quality and timing. Table~\ref{tab:downstream-speedup} reports its HQA and RBC results.

\textbf{Question answering.} We use NarrativeQA, Qasper, MultiFieldQA-en, HotpotQA, 2WikiMultihopQA, and MuSiQue from LongBench, with 200 examples per task except 150 for MultiFieldQA-en, totaling 1,150 examples. Evaluation uses greedy decoding, batch size 1, and at most 32,640 prompt tokens. Table headers use NQA, QAS, MFQA, HQA, 2Wiki, MSQ, and RBC for NarrativeQA, Qasper, MultiFieldQA-en, HotpotQA, 2WikiMultihopQA, MuSiQue, and RepoBench-C, respectively.

\textbf{Code completion.} RepoBench-C uses the official v1.1 32K subset. We sample 50 fixed-seed examples from each cross-file-first, cross-file-random, and in-file setting in both Python and Java, totaling 300 shared examples. Raw-code prompts use no chat template and are capped at 32,640 model-tokenizer tokens. Actual length distributions appear in Table~\ref{tab:downstream-workloads}. Generation uses at most 64 tokens, temperature 0.2, top-$k=1$, top-$p=1$, and official first-line extraction. Edit similarity uses fuzzywuzzy 0.18.0's pure-Python backend. Setting weights follow the selected subset populations: 1,000:940:985 for Python and 1,000:1,000:1,000 for Java, with equal language weights. Exact match is auxiliary. Code quality uses A40 GPUs. Code timing uses A800 GPUs with the same checkpoints and frozen policies.

\textbf{Aggregation.} The main quality average equally weights the six QA scores and RepoBench edit similarity. Component ablations use the same seven-task metric and matched configurations. For MR, we compute each seed's seven-task average first, then report the mean and sample standard deviation across the three seeds. The single-anchor sweep in Table~\ref{tab:llama-single-map-quality} also reports the seven-task average, including RepoBench.

\clearpage
\subsection{Map Training and Profile Calibration}
\label{app:map-training}

Table~\ref{tab:acssp-profiles} lists the anchor depths and verification query windows. All KV maps use rank-64 residual corrections, and all backbone, normalization, and base projection weights remain frozen.

\textbf{Threshold calibration.} ACSSP-B uses disjoint design and validation traces from QA, code, and retrieval workloads in four predeclared length ranges (2-4K, 4-16K, 16-32,640, and 32,641-131,072). Target aggressive acceptance is 50\% in the first two ranges and 75\% in the latter two. One threshold is selected against the lowest-coverage design stratum in each range, including 128K. These thresholds form one frozen schedule for the experiment group. Validation measures realized coverage rather than imposing a task-quality constraint. Held-out 128K acceptance is 75.99\%, 75.95\%, 74.25\%, and 78.30\% for the four main models, and 74.84\% for Qwen3-VL-8B-Instruct. The same calibrated threshold schedule remains frozen for both quality and timing within each experiment. Coverage is an execution target, not a certified quality budget.

\begin{table}[htbp]
\centering
\caption{ACSSP anchor and verification settings (rank 64). The base coverage specifies the nominal profile. The ACSSP-B length-dependent calibration schedule is described in this subsection.}
\label{tab:acssp-profiles}
\maintablefont
\setlength{\tabcolsep}{9pt}
\renewcommand{\arraystretch}{1}
\begin{tabularx}{\linewidth}{>{\raggedright\arraybackslash}p{86pt}*{3}{Y}}
\toprule
Profile & $(a,v,c)$ & $W$ & Base coverage \\
\midrule
\multicolumn{4}{l}{\textbf{Llama-3.1-8B-Instruct}} \\
\rowcolor{acssprow}
\method-F & $(16,17,18)$ & 8 & 75\% \\
\rowcolor{acssprow}
\method-B & $(16,17,20)$ & 8 & 50\% \\
\rowcolor{acssprow}
\method-S & $(18,20,22)$ & 16 & 50\% \\
\midrule
\multicolumn{4}{l}{\textbf{Llama-3.2-3B-Instruct}} \\
\rowcolor{acssprow}
\method-F & $(12,13,14)$ & 8 & 50\% \\
\rowcolor{acssprow}
\method-B & $(12,13,18)$ & 8 & 50\% \\
\rowcolor{acssprow}
\method-S & $(16,18,20)$ & 8 & 50\% \\
\midrule
\multicolumn{4}{l}{\textbf{Qwen3-14B}} \\
\rowcolor{acssprow}
\method-F & $(20,21,22)$ & 8 & 50\% \\
\rowcolor{acssprow}
\method-B & $(22,23,26)$ & 8 & 50\% \\
\rowcolor{acssprow}
\method-S & $(24,26,28)$ & 8 & 50\% \\
\midrule
\multicolumn{4}{l}{\textbf{Ministral-3-8B-Instruct-2512-BF16}} \\
\rowcolor{acssprow}
\method-F & $(17,18,19)$ & 8 & 50\% \\
\rowcolor{acssprow}
\method-B & $(17,18,23)$ & 8 & 50\% \\
\rowcolor{acssprow}
\method-S & $(21,23,25)$ & 8 & 50\% \\
\midrule
\multicolumn{4}{l}{\textbf{Qwen3-4B-Instruct-2507}} \\
\rowcolor{acssprow}
\method-F & $(18,19,20)$ & 8 & 50\% \\
\rowcolor{acssprow}
\method-B & $(18,19,24)$ & 8 & 50\% \\
\rowcolor{acssprow}
\method-S & $(22,24,26)$ & 8 & 50\% \\
\midrule
\multicolumn{4}{l}{\textbf{Qwen3-VL-8B-Instruct}} \\
\rowcolor{acssprow}
\method-B & $(22,23,26)$ & 8 & 50\% \\
\midrule
\multicolumn{4}{l}{\textbf{Gemma-3-12B-it}} \\
\rowcolor{acssprow}
\method-B & $(28,30,32)$ & 8 & 50\% \\
\bottomrule
\end{tabularx}
\end{table}

\textbf{Map fitting.} Maps minimize the teacher-forced distillation objective in Equation~\plaineqref{eq:map-objective}, with the shared settings in Table~\ref{tab:training-record}. Training uses 32 documents from the official PG-19 train split. For six models, eight source records are drawn from each of the 4K/8K/16K/32K source buckets. Qwen3-14B uses 32 source records from the 4K bucket. All records are clipped to 4K before prefix sampling, so source buckets determine document provenance rather than optimization sequence length. Each update draws two records and four prefixes per record, of lengths $\{2,u,2049,4096\}$ with deterministic sampling of $u\in[3,4095]$. The resulting batch contains eight sequences, averaging 2,048.54 prompt tokens each. Conservative maps are fitted on exact native $H_{c}$ states. Deployment uses the hybrid continuation described in Section~\ref{sec:method}.

\begin{table}[htbp]
\centering
\caption{Shared map-training settings. Only the low-rank residual factors are optimized.}
\label{tab:training-record}
\maintablefont
\setlength{\tabcolsep}{6pt}
\renewcommand{\arraystretch}{1}
\begin{tabularx}{\linewidth}{lX}
\toprule
Setting & Value \\
\midrule
Training data & 32 PG-19 training documents; prefixes up to 4,096 tokens \\
Residual rank & 64 \\
Distillation horizon $H$ & 4 teacher-forced continuation tokens \\
Optimizer / initial learning rate & AdamW / $2\times10^{-4}$ \\
Optimization updates & 8,192 \\
Global batch & Eight variable-length sequences per update \\
Sampled prompt tokens & 134,253,265 (plus 262,144 continuation tokens) \\
Anchor-state source & Exact native states for both maps \\
\bottomrule
\end{tabularx}
\end{table}

\textbf{Training-budget comparison.} The count of 134,253,265 in Table~\ref{tab:training-record} is the cumulative number of sampled prompt tokens over 8,192 updates, with repeated prefixes from 32 documents. The additional 262,144 tokens are teacher-forced continuations. It is not the size of a unique-token corpus. SwiftKV reports a roughly 680M-token mixture of Ultrachat, SlimOrca, and OpenHermes-2.5 and two training epochs \citep{qiao2025swiftkv}, yielding a nominal cumulative exposure of $680\mathrm{M}\times2\approx1.36\mathrm{B}$ training tokens. This estimate counts repeated dataset passes. The paper does not separate prompt-only tokens from response tokens, so it is not an exact prompt-only count. These cumulative token exposures describe the training recipes rather than matched compute. Actual GPU-hours also depend on hardware, sequence lengths, objectives, and the number of separately fitted maps. The released-checkpoint comparison does not isolate the effect of training budget.

\textbf{Constructor capacity.} For one projection of shape $d\times q$, a rank-$r$ residual correction trains $r(d+q)$ factor entries while freezing the $dq$ base entries. On the same fixed features and squared reconstruction objective, the nested constructor families satisfy $\mathcal E_{\mathrm{full}}^\star\leq\mathcal E_{r}^\star\leq\mathcal E_{\mathrm{frozen}}$. Thus low-rank adaptation can improve attainable fidelity over frozen projections, but unrestricted adaptation has at least as much capacity. This ordering does not rank the task quality of trained ACSSP and SwiftKV checkpoints, which use different adaptation recipes.

\clearpage
\subsection{Runtime and Timing Protocol}
\label{app:timing-protocol}

\textbf{Runtime.} Timing uses NVIDIA A800 GPUs (80\,GB), vLLM 0.11.0, PyTorch 2.8.0, BF16 weights and KV caches, batch size 1, eager execution, disabled prefix caching, and a 0.70 memory budget. Qwen3-14B and Gemma-3-12B-it use tensor parallelism 2, while Qwen3-VL-8B-Instruct uses tensor parallelism 1. Each method is compared with a Native reference on the same device or matched tensor-parallel configuration. Qwen3-14B uses YaRN factor 4 at 128K with original context length 32,768. SwiftKV runs in the adapted vLLM runtime. Its RULER and HotpotQA timings use workload-specific matched Native controls. RepoBench timing compares SwiftKV and Native on the same GPU.

\textbf{RULER workload and metrics.} We adapt RULER \citep{hsieh2024ruler} \texttt{niah\_single\_1}, using deterministic split-specific keys and insertion depths at 2K/8K/32K/128K lengths. Prompts reserve 128 context positions and fit whole filler units without truncating the needle or query. Actual token counts vary slightly with the tokenizer. Each method processes the same 20 requests per length, generates one token, and is measured in three repetitions with four excluded warmups per repetition. TTFT speedup is matched mean Native TTFT divided by mean method TTFT. Input token throughput (tokens/s) is total prompt tokens divided by generation-call wall time within a repetition, averaged across repetitions.

\textbf{Downstream timing.} We replay all 200 HotpotQA and 300 RepoBench examples using the quality checkpoints, prompt processing, anchors, verification settings, and frozen thresholds. Timing measures the first generated token, while quality uses full generation. Each method uses three repetitions with four excluded warmups and a matched Native control. Table~\ref{tab:downstream-workloads} reports actual lengths and reference latencies.

\begin{table}[!htbp]
\centering
\caption{Downstream prompt-length distributions and Native TTFT references.}
\label{tab:downstream-workloads}
\maintablefont
\setlength{\tabcolsep}{3pt}
\renewcommand{\arraystretch}{1}
\begin{tabularx}{\linewidth}{>{\raggedright\arraybackslash}p{170pt}l*{4}{Y}}
\toprule
Model & Task & $N$ & Median & P90 & TTFT (ms) \\
\midrule
Llama-3.1-8B-Instruct & HQA & 200 & 14314 & 16348 & 1045.4 \\
Llama-3.1-8B-Instruct & RBC & 300 & 21080 & 23878 & 1935.4 \\
Llama-3.1-8B-Instruct (SwiftKV) & HQA & 200 & 14314 & 16348 & 1047.0 \\
Llama-3.1-8B-Instruct (SwiftKV) & RBC & 300 & 21080 & 23878 & 1935.4 \\
Llama-3.2-3B-Instruct & HQA & 200 & 14314 & 16348 & 511.0 \\
Llama-3.2-3B-Instruct & RBC & 300 & 21080 & 23878 & 977.4 \\
Qwen3-14B & HQA & 200 & 15033 & 17037 & 1106.4 \\
Qwen3-14B & RBC & 300 & 21220 & 24081 & 1904.8 \\
Ministral-3-8B-Instruct-2512-BF16 & HQA & 200 & 15654 & 17685 & 1286.6 \\
Ministral-3-8B-Instruct-2512-BF16 & RBC & 300 & 22942 & 26122 & 2403.4 \\
Qwen3-4B-Instruct-2507 & HQA & 200 & 15029 & 17033 & 817.8 \\
Qwen3-4B-Instruct-2507 & RBC & 300 & 21220 & 24081 & 1510.4 \\
Qwen3-VL-8B-Instruct & HQA & 200 & 15029 & 17029 & 1182.4 \\
Qwen3-VL-8B-Instruct & RBC & 300 & 21220 & 24081 & 2086.7 \\
Gemma-3-12B-it & HQA & 200 & 14945 & 16973 & 829.5 \\
Gemma-3-12B-it & RBC & 300 & 25709 & 29450 & 1668.2 \\
\bottomrule
\end{tabularx}
\end{table}

\textbf{Policy matching and uncertainty.} Each experiment group, including component, verification, and routing-seed comparisons, uses a shared calibration fixed before evaluation. Within each evaluated variant, quality and timing use identical checkpoints, anchors, verification settings, and the frozen threshold schedule by input-length range. Ablations change only their specified components. Quality and timing do not trigger separate calibration. Method order is interleaved across repetitions. Timing reports use 95\% percentile intervals from 10,000 paired crossed request/repetition bootstrap draws. No outliers are removed. Measurements include mapping, verification, routing, compaction, cache writes, and tensor-parallel synchronization.

\textbf{Long-context QA protocol.} Table~\ref{tab:ruler-quality} pairs adapted RULER QA$_2$ quality with TTFT speedup at 32K and 128K, separately from the single-needle timing workload. We use the RULER HotpotQA reader and prompt template, preserve every original context document, and add deterministically shuffled distractor documents up to the tokenizer-specific budget, reserving 128 tokens for generation. Inputs are shared across methods within each model and length. No answer-dependent document selection is used. Quality uses 200 requests, while timing uses the first 20 requests, with the next four as excluded warmups in each of three repetitions. Both evaluations use the same checkpoints and frozen policies on two A800 GPUs. Timing generates one token, whereas quality permits up to 128. These speedups refer to TTFT, not full-response latency. Each reported timing mean includes all three repetitions.

\textbf{Seven-task timing protocol.} Table~\ref{tab:all-model-seven-task-speed} uses A800 GPUs, batch size 1, and one output token. Qwen3-14B and Gemma-3-12B-it use TP=2, while all other models use TP=1. Each QA repetition replays the full task inputs before four excluded warmups and formal measurement of all 200 requests (150 for MFQA). The three-repetition QA comparisons use same-device Native controls. RBC timing uses 300 requests, three repetitions, matched Native controls, and four excluded warmups per repetition. QA and RBC latencies are aggregated separately before computing task-wise speedups.

\clearpage

\subsection{Complete Quality and Efficiency Results}
\label{app:extended-efficiency}

\textbf{Downstream quality.} Table~\ref{tab:all-model-profile-quality} shows higher mean quality for ACSSP-B than POP on every model. Safe raises the largest gain to 7.47 points.

\begin{table}[htbp]
\centering
\caption{Seven-model quality comparison on the same 1,450-example protocol. ACSSP-F, ACSSP-B, and ACSSP-S denote the evaluated profile choices.}
\label{tab:all-model-profile-quality}
\maintablefont
\setlength{\tabcolsep}{1.5pt}
\renewcommand{\arraystretch}{1}
\begin{tabularx}{\linewidth}{>{\raggedright\arraybackslash}p{86pt}*{8}{Y}}
\toprule
Method & NQA & QAS & MFQA & HQA & 2Wiki & MSQ & RBC & Avg. \\
\midrule
\multicolumn{9}{l}{\textbf{Llama-3.1-8B-Instruct}} \\
Native & 27.54 & 44.73 & 56.08 & 57.55 & 49.63 & 33.01 & 66.07 & 47.80 \\
POP & 27.90 & 43.19 & 53.93 & 54.09 & 47.13 & 29.02 & 58.56 & 44.83 \\
SwiftKV & 29.15 & 45.76 & 55.58 & 56.06 & 43.74 & 31.30 & 65.96 & 46.79 \\
\rowcolor{acssprow} \method-F & 27.94 & 42.53 & 53.80 & 56.92 & 46.49 & 26.86 & 60.09 & 44.95 \\
\rowcolor{acssprow} \method-B & 29.37 & 42.03 & 53.94 & 57.81 & 47.51 & 31.94 & 61.88 & 46.35 \\
\rowcolor{acssprow} \method-S & 29.80 & 44.12 & 53.06 & 56.73 & 49.49 & 31.20 & 63.48 & 46.84 \\
\midrule
\multicolumn{9}{l}{\textbf{Llama-3.2-3B-Instruct}} \\
Native & 25.09 & 39.99 & 50.69 & 53.09 & 39.15 & 25.06 & 62.79 & 42.27 \\
POP & 20.12 & 33.07 & 44.44 & 45.76 & 33.24 & 19.07 & 55.42 & 35.87 \\
\rowcolor{acssprow} \method-F & 19.97 & 33.03 & 45.11 & 47.26 & 32.10 & 21.56 & 56.24 & 36.47 \\
\rowcolor{acssprow} \method-B & 21.49 & 37.50 & 48.86 & 52.99 & 37.35 & 24.01 & 62.12 & 40.62 \\
\rowcolor{acssprow} \method-S & 22.99 & 39.54 & 48.43 & 52.51 & 39.16 & 21.70 & 61.88 & 40.89 \\
\midrule
\multicolumn{9}{l}{\textbf{Qwen3-14B}} \\
Native & 28.02 & 45.68 & 53.65 & 63.53 & 54.32 & 40.47 & 70.46 & 50.88 \\
POP & 25.95 & 44.36 & 46.71 & 59.05 & 44.83 & 32.70 & 66.17 & 45.68 \\
\rowcolor{acssprow} \method-B & 25.53 & 47.01 & 47.84 & 57.73 & 42.16 & 38.21 & 68.71 & 46.74 \\
\rowcolor{acssprow} \method-S & 27.88 & 46.37 & 51.27 & 61.95 & 49.70 & 39.39 & 70.48 & 49.58 \\
\midrule
\multicolumn{9}{l}{\textbf{Ministral-3-8B-Instruct-2512-BF16}} \\
Native & 27.34 & 45.47 & 44.98 & 61.28 & 54.74 & 38.71 & 69.86 & 48.91 \\
POP & 22.82 & 36.50 & 38.70 & 47.32 & 43.14 & 28.62 & 52.62 & 38.53 \\
\rowcolor{acssprow} \method-B & 27.23 & 40.78 & 43.95 & 53.65 & 47.58 & 34.61 & 59.51 & 43.90 \\
\rowcolor{acssprow} \method-S & 29.47 & 41.79 & 44.46 & 57.64 & 51.47 & 34.61 & 62.59 & 46.00 \\
\midrule
\multicolumn{9}{l}{\textbf{Qwen3-4B-Instruct-2507}} \\
Native & 27.97 & 45.00 & 50.30 & 59.12 & 43.43 & 24.31 & 68.65 & 45.54 \\
POP & 24.64 & 41.79 & 49.97 & 55.58 & 43.29 & 21.20 & 64.79 & 43.04 \\
\rowcolor{acssprow} \method-B & 25.64 & 41.92 & 49.17 & 56.33 & 40.93 & 21.88 & 66.92 & 43.26 \\
\rowcolor{acssprow} \method-S & 26.55 & 42.89 & 50.92 & 57.37 & 38.62 & 22.84 & 66.86 & 43.72 \\
\midrule
\multicolumn{9}{l}{\textbf{Qwen3-VL-8B-Instruct}} \\
Native & 33.38 & 47.71 & 53.55 & 65.78 & 56.63 & 37.30 & 67.96 & 51.76 \\
POP & 32.49 & 47.80 & 53.60 & 66.62 & 54.88 & 38.21 & 63.77 & 51.05 \\
\rowcolor{acssprow} \method-B & 31.37 & 48.11 & 53.76 & 66.36 & 56.87 & 37.07 & 65.56 & 51.30 \\
\midrule
\multicolumn{9}{l}{\textbf{Gemma-3-12B-it}} \\
Native & 25.12 & 42.13 & 56.88 & 59.84 & 53.17 & 36.95 & 67.12 & 48.74 \\
POP & 23.54 & 41.22 & 56.36 & 59.28 & 52.09 & 34.34 & 65.57 & 47.49 \\
\rowcolor{acssprow} \method-F & 24.27 & 42.81 & 57.67 & 59.34 & 54.63 & 35.48 & 66.74 & 48.70 \\
\rowcolor{acssprow} \method-B & 22.87 & 42.29 & 56.97 & 59.21 & 54.16 & 36.24 & 67.26 & 48.43 \\
\bottomrule
\end{tabularx}
\end{table}

\textbf{Downstream efficiency.} ACSSP-B improves mean task-wise TTFT speedup over POP on five of seven models (Table~\ref{tab:all-model-seven-task-speed}), including $1.512\times$ versus $1.389\times$ on Llama-3.1-8B-Instruct. Together with the quality table, this establishes joint improvements in the two reported means on those five models.

\begin{table}[htbp]
\centering
\caption{Seven-task downstream TTFT speedup ($\times$) for Native, POP, and ACSSP across seven models. Each task reports the ratio of three-repetition mean Native TTFT to method TTFT. Avg. is the unweighted arithmetic mean of the seven task speedups, not a pooled-latency speedup. Warmup and device-matching protocols are specified in Appendix~\ref{app:timing-protocol}. Native is normalized to one.}
\label{tab:all-model-seven-task-speed}
\maintablefont
\setlength{\tabcolsep}{1.5pt}
\renewcommand{\arraystretch}{0.95}
\begin{tabularx}{\linewidth}{>{\raggedright\arraybackslash}p{86pt}*{8}{Y}}
\toprule
Method & NQA & QAS & MFQA & HQA & 2Wiki & MSQ & RBC & Avg. \\
\midrule
\multicolumn{9}{l}{\textbf{Llama-3.1-8B-Instruct}} \\
Native & 1.000 & 1.000 & 1.000 & 1.000 & 1.000 & 1.000 & 1.000 & 1.000 \\
POP & 1.407 & 1.367 & 1.375 & 1.391 & 1.385 & 1.397 & 1.404 & 1.389 \\
\rowcolor{acssprow} \method-F & 1.639 & 1.497 & 1.531 & 1.579 & 1.535 & 1.589 & 1.615 & 1.569 \\
\rowcolor{acssprow} \method-B & 1.597 & 1.466 & 1.488 & 1.531 & 1.490 & 1.539 & 1.476 & 1.512 \\
\rowcolor{acssprow} \method-S & 1.421 & 1.315 & 1.345 & 1.378 & 1.352 & 1.381 & 1.394 & 1.369 \\
\midrule
\multicolumn{9}{l}{\textbf{Llama-3.2-3B-Instruct}} \\
Native & 1.000 & 1.000 & 1.000 & 1.000 & 1.000 & 1.000 & 1.000 & 1.000 \\
POP & 1.407 & 1.339 & 1.353 & 1.379 & 1.352 & 1.385 & 1.396 & 1.373 \\
\rowcolor{acssprow} \method-F & 1.722 & 1.463 & 1.508 & 1.607 & 1.519 & 1.630 & 1.477 & 1.561 \\
\rowcolor{acssprow} \method-B & 1.585 & 1.397 & 1.406 & 1.513 & 1.435 & 1.518 & 1.554 & 1.487 \\
\rowcolor{acssprow} \method-S & 1.344 & 1.205 & 1.223 & 1.276 & 1.231 & 1.283 & 1.314 & 1.268 \\
\midrule
\multicolumn{9}{l}{\textbf{Qwen3-14B}} \\
Native & 1.000 & 1.000 & 1.000 & 1.000 & 1.000 & 1.000 & 1.000 & 1.000 \\
POP & 1.433 & 1.393 & 1.403 & 1.417 & 1.404 & 1.420 & 1.423 & 1.413 \\
\rowcolor{acssprow} \method-B & 1.471 & 1.354 & 1.374 & 1.431 & 1.389 & 1.452 & 1.381 & 1.407 \\
\rowcolor{acssprow} \method-S & 1.362 & 1.274 & 1.292 & 1.328 & 1.298 & 1.339 & 1.338 & 1.319 \\
\midrule
\multicolumn{9}{l}{\textbf{Ministral-3-8B-Instruct-2512-BF16}} \\
Native & 1.000 & 1.000 & 1.000 & 1.000 & 1.000 & 1.000 & 1.000 & 1.000 \\
POP & 1.409 & 1.360 & 1.369 & 1.390 & 1.374 & 1.395 & 1.407 & 1.386 \\
\rowcolor{acssprow} \method-B & 1.521 & 1.380 & 1.410 & 1.489 & 1.431 & 1.514 & 1.453 & 1.457 \\
\rowcolor{acssprow} \method-S & 1.324 & 1.238 & 1.253 & 1.290 & 1.258 & 1.301 & 1.315 & 1.282 \\
\midrule
\multicolumn{9}{l}{\textbf{Qwen3-4B-Instruct-2507}} \\
Native & 1.000 & 1.000 & 1.000 & 1.000 & 1.000 & 1.000 & 1.000 & 1.000 \\
POP & 1.443 & 1.372 & 1.388 & 1.415 & 1.392 & 1.421 & 1.432 & 1.409 \\
\rowcolor{acssprow} \method-B & 1.521 & 1.355 & 1.384 & 1.482 & 1.412 & 1.511 & 1.400 & 1.438 \\
\rowcolor{acssprow} \method-S & 1.344 & 1.225 & 1.250 & 1.300 & 1.261 & 1.315 & 1.331 & 1.289 \\
\midrule
\multicolumn{9}{l}{\textbf{Qwen3-VL-8B-Instruct}} \\
Native & 1.000 & 1.000 & 1.000 & 1.000 & 1.000 & 1.000 & 1.000 & 1.000 \\
POP & 1.347 & 1.311 & 1.319 & 1.334 & 1.322 & 1.336 & 1.343 & 1.330 \\
\rowcolor{acssprow} \method-B & 1.401 & 1.305 & 1.323 & 1.362 & 1.327 & 1.372 & 1.359 & 1.350 \\
\midrule
\multicolumn{9}{l}{\textbf{Gemma-3-12B-it}} \\
Native & 1.000 & 1.000 & 1.000 & 1.000 & 1.000 & 1.000 & 1.000 & 1.000 \\
POP & 1.415 & 1.367 & 1.380 & 1.399 & 1.382 & 1.405 & 1.418 & 1.395 \\
\rowcolor{acssprow} \method-F & 1.511 & 1.361 & 1.393 & 1.460 & 1.404 & 1.484 & 1.491 & 1.444 \\
\rowcolor{acssprow} \method-B & 1.365 & 1.255 & 1.290 & 1.335 & 1.297 & 1.347 & 1.363 & 1.322 \\
\bottomrule
\end{tabularx}
\end{table}

\textbf{Context-length scaling.} ACSSP-B exceeds POP at both 32K and 128K on six of seven models (Table~\ref{tab:all-model-profile-speed}). All ACSSP-B profiles have higher speedup at 128K than at 2K. HQA/RBC columns report the downstream comparisons from the main text.

\begin{table}[htbp]
\centering
\caption{Cross-model end-to-end TTFT speedup and input token throughput for the same selected profiles as Table~\ref{tab:all-model-profile-quality}. RULER and downstream speedups are ratios of the matched mean Native TTFT to the method mean over repeated measurements. Throughput uses the same requests. Mapping, verification, routing, cache writes, and TP synchronization are included. }
\label{tab:all-model-profile-speed}
\maintablefont
\setlength{\tabcolsep}{1.5pt}
\renewcommand{\arraystretch}{1}
\begin{tabularx}{\linewidth}{>{\raggedright\arraybackslash}p{86pt}*{10}{Y}}
\toprule
 & \multicolumn{4}{c}{\shortstack{RULER TTFT\\speedup, $\times$}} & \multicolumn{4}{c}{\shortstack{Input token throughput\\(tokens/s)}} & \multicolumn{2}{c}{\shortstack{TTFT\\speedup, $\times$}} \\
\cmidrule(lr){2-5}\cmidrule(lr){6-9}\cmidrule(lr){10-11}
Method & 2K & 8K & 32K & 128K & 2K & 8K & 32K & 128K & HQA & RBC \\
\midrule
\multicolumn{11}{l}{\textbf{Llama-3.1-8B-Instruct}} \\
Native & 1.000 & 1.000 & 1.000 & 1.000 & 14616 & 13718 & 9394 & 3792 & 1.000 & 1.000 \\
POP & 1.321 & 1.380 & 1.416 & 1.438 & 19312 & 18924 & 13299 & 5454 & 1.394 & 1.404 \\
\rowcolor{acssprow} \method-F & 1.403 & 1.545 & 1.678 & 1.773 & 20503 & 21191 & 15760 & 6723 & 1.583 & 1.615 \\
\rowcolor{acssprow} \method-B & 1.396 & 1.520 & 1.660 & 1.721 & 20382 & 20842 & 15596 & 6527 & 1.532 & 1.476 \\
\rowcolor{acssprow} \method-S & 1.273 & 1.385 & 1.469 & 1.502 & 18591 & 18992 & 13803 & 5695 & 1.376 & 1.394 \\
\midrule
\multicolumn{11}{l}{\textbf{Llama-3.2-3B-Instruct}} \\
Native & 1.000 & 1.000 & 1.000 & 1.000 & 32968 & 29547 & 17745 & 6300 & 1.000 & 1.000 \\
POP & 1.254 & 1.348 & 1.414 & 1.454 & 41276 & 39796 & 25082 & 9162 & 1.377 & 1.396 \\
\rowcolor{acssprow} \method-F & 1.210 & 1.505 & 1.767 & 1.948 & 39863 & 44576 & 31634 & 12363 & 1.589 & 1.477 \\
\rowcolor{acssprow} \method-B & 1.223 & 1.388 & 1.654 & 1.713 & 40241 & 40972 & 29336 & 10795 & 1.510 & 1.554 \\
\rowcolor{acssprow} \method-S & 1.085 & 1.260 & 1.386 & 1.416 & 36359 & 37831 & 25116 & 9131 & 1.277 & 1.314 \\
\midrule
\multicolumn{11}{l}{\textbf{Qwen3-14B}} \\
Native & 1.000 & 1.000 & 1.000 & 1.000 & 13907 & 13306 & 9902 & 4496 & 1.000 & 1.000 \\
POP & 1.331 & 1.400 & 1.438 & 1.462 & 18487 & 18621 & 14239 & 6575 & 1.416 & 1.423 \\
\rowcolor{acssprow} \method-B & 1.244 & 1.372 & 1.489 & 1.564 & 17286 & 18248 & 14739 & 7032 & 1.429 & 1.381 \\
\rowcolor{acssprow} \method-S & 1.196 & 1.308 & 1.380 & 1.425 & 16513 & 17107 & 13517 & 6358 & 1.326 & 1.338 \\
\midrule
\multicolumn{11}{l}{\textbf{Ministral-3-8B-Instruct-2512-BF16}} \\
Native & 1.000 & 1.000 & 1.000 & 1.000 & 13067 & 12409 & 8518 & 3553 & 1.000 & 1.000 \\
POP & 1.294 & 1.371 & 1.421 & 1.452 & 16891 & 17008 & 12107 & 5159 & 1.392 & 1.407 \\
\rowcolor{acssprow} \method-B & 1.243 & 1.423 & 1.599 & 1.641 & 16229 & 17652 & 13621 & 5831 & 1.496 & 1.453 \\
\rowcolor{acssprow} \method-S & 1.101 & 1.268 & 1.345 & 1.382 & 14251 & 15494 & 11457 & 4872 & 1.295 & 1.315 \\
\midrule
\multicolumn{11}{l}{\textbf{Qwen3-4B-Instruct-2507}} \\
Native & 1.000 & 1.000 & 1.000 & 1.000 & 22900 & 19939 & 11208 & 3774 & 1.000 & 1.000 \\
POP & 1.299 & 1.389 & 1.448 & 1.489 & 29722 & 27693 & 16227 & 5619 & 1.417 & 1.432 \\
\rowcolor{acssprow} \method-B & 1.223 & 1.400 & 1.565 & 1.625 & 27969 & 27905 & 17543 & 6133 & 1.486 & 1.400 \\
\rowcolor{acssprow} \method-S & 1.064 & 1.269 & 1.374 & 1.410 & 24388 & 25681 & 15692 & 5378 & 1.303 & 1.331 \\
\midrule
\multicolumn{11}{l}{\textbf{Qwen3-VL-8B-Instruct}} \\
Native & 1.000 & 1.000 & 1.000 & 1.000 & 13872 & 12921 & 8641 & 3427 & 1.000 & 1.000 \\
POP & 1.267 & 1.322 & 1.349 & 1.374 & 17562 & 17074 & 11655 & 4707 & 1.333 & 1.343 \\
\rowcolor{acssprow} \method-B & 1.210 & 1.344 & 1.428 & 1.441 & 16778 & 17357 & 12341 & 4937 & 1.361 & 1.359 \\
\midrule
\multicolumn{11}{l}{\textbf{Gemma-3-12B-it}} \\
Native & 1.000 & 1.000 & 1.000 & 1.000 & 14688 & 16429 & 15312 & 11261 & 1.000 & 1.000 \\
POP & 1.312 & 1.377 & 1.421 & 1.468 & 19250 & 22619 & 21762 & 16526 & 1.399 & 1.418 \\
\rowcolor{acssprow} \method-F & 1.050 & 1.461 & 1.559 & 1.524 & 15417 & 23865 & 23638 & 16971 & 1.460 & 1.491 \\
\rowcolor{acssprow} \method-B & 0.989 & 1.313 & 1.381 & 1.433 & 14532 & 21573 & 21142 & 16138 & 1.334 & 1.363 \\
\bottomrule
\end{tabularx}
\end{table}

\textbf{Long-context QA.} At 128K, ACSSP-B improves accuracy and TTFT speedup over POP on five models, and matches accuracy with higher speed on Llama-3.1-8B-Instruct (Table~\ref{tab:ruler-quality}). Llama-3.2-3B-Instruct gains 14.5 accuracy points. 

\begin{table}[htbp]
\centering
\caption{Adapted RULER QA$_2$ (HotpotQA) accuracy (Acc., \%) and TTFT speedup ($\times$) on two A800 GPUs (TP=2). Quality uses 200 requests, greedy decoding, and at most 128 output tokens, scored by case-insensitive answer substring. Timing uses 20 requests from the same workload, one output token, and three repetitions with four excluded warmups each. Speedup is the matched mean Native TTFT divided by the method mean. These are QA$_2$ timings, not the single-needle timings in Figure~\ref{fig:context-speedup}.}
\label{tab:ruler-quality}
\maintablefont
\setlength{\tabcolsep}{6pt}
\renewcommand{\arraystretch}{1}
\begin{tabularx}{\linewidth}{>{\raggedright\arraybackslash}p{100pt}*{4}{Y}}
\toprule
 & \multicolumn{2}{c}{32K} & \multicolumn{2}{c}{128K} \\
\cmidrule(lr){2-3}\cmidrule(lr){4-5}
Method & Acc. & $\times$ & Acc. & $\times$ \\
\midrule
\multicolumn{5}{l}{\textbf{Llama-3.1-8B-Instruct}} \\
Native & 54.5 & 1.000 & 41.5 & 1.000 \\
POP & 50.0 & 1.402 & 39.5 & 1.433 \\
SwiftKV & 52.5 & 1.884 & 40.5 & 1.949 \\
\rowcolor{acssprow} \method-F & 52.5 & 1.590 & 43.0 & 1.729 \\
\rowcolor{acssprow} \method-B & 53.5 & 1.559 & 39.5 & 1.677 \\
\rowcolor{acssprow} \method-S & 53.5 & 1.389 & 43.5 & 1.432 \\
\midrule
\multicolumn{5}{l}{\textbf{Llama-3.2-3B-Instruct}} \\
Native & 47.5 & 1.000 & 42.0 & 1.000 \\
POP & 26.0 & 1.396 & 23.0 & 1.444 \\
\rowcolor{acssprow} \method-F & 41.5 & 1.640 & 28.0 & 1.909 \\
\rowcolor{acssprow} \method-B & 45.0 & 1.555 & 37.5 & 1.771 \\
\rowcolor{acssprow} \method-S & 45.0 & 1.299 & 38.5 & 1.341 \\
\midrule
\multicolumn{5}{l}{\textbf{Qwen3-14B}} \\
Native & 57.0 & 1.000 & 51.5 & 1.000 \\
POP & 51.5 & 1.440 & 41.0 & 1.465 \\
\rowcolor{acssprow} \method-B & 52.0 & 1.506 & 47.0 & 1.583 \\
\rowcolor{acssprow} \method-S & 57.5 & 1.379 & 50.5 & 1.387 \\
\midrule
\multicolumn{5}{l}{\textbf{Ministral-3-8B-Instruct-2512-BF16}} \\
Native & 53.5 & 1.000 & 45.5 & 1.000 \\
POP & 51.5 & 1.407 & 30.0 & 1.449 \\
\rowcolor{acssprow} \method-B & 56.0 & 1.497 & 40.0 & 1.452 \\
\rowcolor{acssprow} \method-S & 49.0 & 1.295 & 37.5 & 1.299 \\
\midrule
\multicolumn{5}{l}{\textbf{Qwen3-4B-Instruct-2507}} \\
Native & 58.0 & 1.000 & 45.0 & 1.000 \\
POP & 59.5 & 1.435 & 42.5 & 1.480 \\
\rowcolor{acssprow} \method-B & 65.5 & 1.508 & 45.5 & 1.653 \\
\rowcolor{acssprow} \method-S & 61.0 & 1.318 & 46.5 & 1.376 \\
\midrule
\multicolumn{5}{l}{\textbf{Qwen3-VL-8B-Instruct}} \\
Native & 52.0 & 1.000 & 41.5 & 1.000 \\
POP & 54.0 & 1.343 & 37.0 & 1.370 \\
\rowcolor{acssprow} \method-B & 52.0 & 1.359 & 39.0 & 1.389 \\
\midrule
\multicolumn{5}{l}{\textbf{Gemma-3-12B-it}} \\
Native & 50.0 & 1.000 & 30.5 & 1.000 \\
POP & 49.5 & 1.422 & 31.0 & 1.468 \\
\rowcolor{acssprow} \method-F & 50.5 & 1.537 & 29.0 & 1.343 \\
\rowcolor{acssprow} \method-B & 51.0 & 1.380 & 29.5 & 1.431 \\
\bottomrule
\end{tabularx}
\end{table}

\clearpage

\subsection{Fixed-Depth and Component Comparisons}
\label{app:single-anchor}
\label{app:component-comparisons}

\textbf{Component protocol.} MA, MC, and MR use the same aggressive and conservative maps and anchors $(a,v,c)=(16,17,20)$ with $W=8$. MA selects the aggressive route for every eligible token, MC selects the conservative route, and MR randomizes token identities at ACSSP-B's per-request aggressive counts. The final token remains protected. Tables~\ref{tab:component-ablation} and~\ref{tab:component-seven-task-speed} report quality and timing, respectively. RULER and downstream speedups refer to their own workloads.

\begin{table}[htbp]
\centering
\caption{Llama-3.1-8B-Instruct component ablation: seven-task quality and RULER TTFT speedup ($\times$). MR averages three seeds.}
\label{tab:component-ablation}
\maintablefont
\setlength{\tabcolsep}{1.5pt}
\renewcommand{\arraystretch}{0.95}
\begin{tabularx}{\linewidth}{>{\raggedright\arraybackslash}p{86pt}*{10}{Y}}
\toprule
Method & NQA & QAS & MFQA & HQA & 2Wiki & MSQ & RBC & Avg. & 32K & 128K \\
\midrule
Native & 27.54 & 44.73 & 56.08 & 57.55 & 49.63 & 33.01 & 66.07 & 47.80 & 1.000 & 1.000 \\
MA & 26.19 & 39.97 & 50.53 & 51.68 & 37.43 & 27.97 & 60.39 & 42.02 & 1.722 & 1.817 \\
MC & 31.28 & 42.42 & 55.22 & 57.65 & 46.88 & 32.24 & 61.68 & 46.77 & 1.495 & 1.557 \\
MR (mean) & 28.36 & 40.74 & 52.16 & 53.83 & 43.10 & 28.38 & 60.80 & 43.91 & 1.602 & 1.599 \\
\rowcolor{acssprow}
\method-B & 29.37 & 42.03 & 53.94 & 57.81 & 47.51 & 31.94 & 61.88 & 46.35 & 1.657 & 1.723 \\
\bottomrule
\end{tabularx}
\end{table}

\begin{table}[htbp]
\centering
\caption{Llama-3.1-8B-Instruct component-ablation TTFT speedup ($\times$). Each task divides three-repetition mean Native TTFT by method TTFT. Avg. is the arithmetic mean of seven task ratios. MR averages the three device-matched seed speedups.}
\label{tab:component-seven-task-speed}
\maintablefont
\setlength{\tabcolsep}{1.5pt}
\renewcommand{\arraystretch}{0.95}
\begin{tabularx}{\linewidth}{>{\raggedright\arraybackslash}p{86pt}*{8}{Y}}
\toprule
Method & NQA & QAS & MFQA & HQA & 2Wiki & MSQ & RBC & Avg. \\
\midrule
Native & 1.000 & 1.000 & 1.000 & 1.000 & 1.000 & 1.000 & 1.000 & 1.000 \\
MA & 1.696 & 1.573 & 1.607 & 1.651 & 1.615 & 1.664 & 1.689 & 1.642 \\
MC & 1.484 & 1.401 & 1.425 & 1.449 & 1.426 & 1.457 & 1.467 & 1.444 \\
MR (mean) & 1.597 & 1.465 & 1.487 & 1.529 & 1.488 & 1.537 & 1.579 & 1.526 \\
\rowcolor{acssprow} \method-B & 1.596 & 1.467 & 1.494 & 1.531 & 1.493 & 1.539 & 1.562 & 1.526 \\
\bottomrule
\end{tabularx}
\end{table}

\begin{figure}[htbp]
\centering
\includegraphics[width=\linewidth]{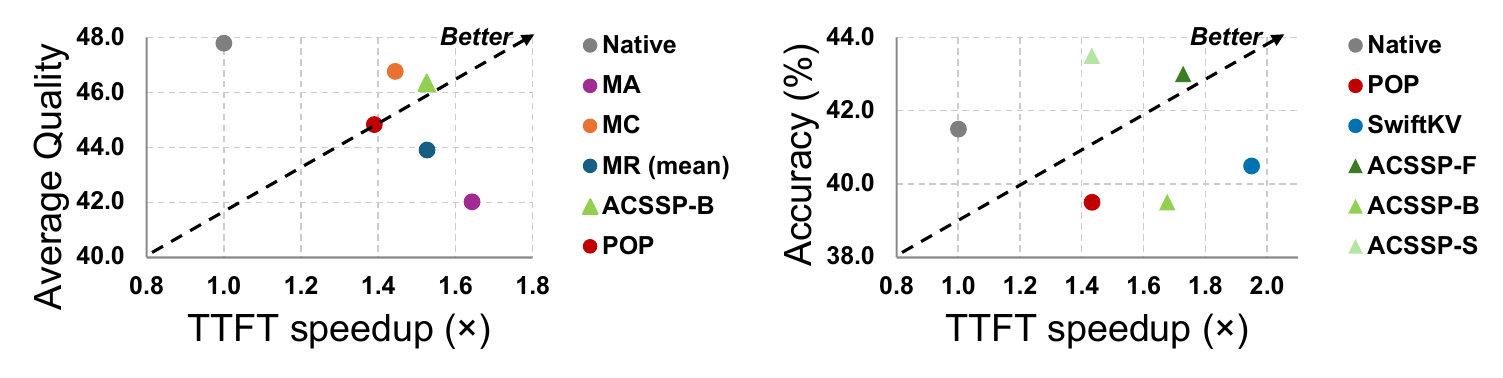}
\caption{Llama-3.1-8B-Instruct quality-speed trade-offs. \textbf{Left:} seven-task mean quality versus the arithmetic mean of task-level TTFT speedups. MR averages three seeds. \textbf{Right:} 128K RULER QA$_2$ accuracy versus TTFT speedup on that workload. Higher values on both axes are better.}
\label{fig:component-pareto}
\end{figure}

\textbf{Quality-speed trade-offs.} Figure~\ref{fig:component-pareto} shows that ACSSP-B gains 2.44 quality points over MR at the same rounded mean task-wise speedup. Compared with MC, it increases mean speedup by 5.7\% with a 0.42-point quality decrease, recovering most of the conservative route's quality at a faster operating point.

On 128K QA$_2$, Fast improves over POP in both accuracy (43.0\% versus 39.5\%) and speedup ($1.729\times$ versus $1.433\times$). Safe reaches 43.5\% at $1.432\times$, while ACSSP-B matches POP's accuracy at $1.677\times$. SwiftKV is faster ($1.949\times$) but scores 40.5\%, below Fast and Safe. Fast also exceeds ACSSP-B on this workload, so profile ordering depends on the task. These measured points demonstrate distinct quality-speed choices. 

\textbf{Verification-control protocol.} Table~\ref{tab:llama-pop-verification-quality} fixes the construction anchor at $m_{22}$. POP-W24-Native uses verification boundary $m_{24}$, $W=8$, and frozen routing thresholds. Its fused route-map merge is disabled because it is incompatible with frozen-projection mappers. All controls are evaluated on the same seven-task quality suite. RULER timings include their construction and verification costs.

\begin{figure}[htbp]
\centering
\includegraphics[width=0.5\linewidth]{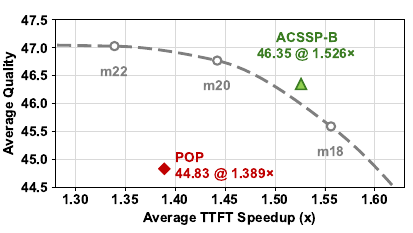}
\caption{Quality-latency trade-off. Llama-3.1-8B-Instruct seven-task mean quality against the mean task-wise TTFT speedup.}
\label{fig:map-pareto}
\end{figure}

\textbf{Fixed-anchor construction.} The rank-64 sweep retains all KV positions and full-depth decoding, varying only the exit anchor without verification or routing. From $m_{12}$ to $m_{20}$, mean quality rises from 27.79 to 46.77 as mean speedup falls from $2.053\times$ to $1.442\times$ (Tables~\ref{tab:llama-single-map-quality}-\ref{tab:single-map-seven-task-speed}). Figure~\ref{fig:map-pareto} places these anchors on the quality-latency plane together with POP and ACSSP-B. Fitting the three anchors that bracket the operating region gives a fixed-depth frontier of 45.99 at $1.526\times$, where ACSSP-B reaches 46.35, while POP falls 2.12 points below the frontier at its own speedup.

\begin{table}[htbp]
\centering
\caption{Llama-3.1-8B-Instruct rank-64 single-anchor quality. Nonfinal tokens exit at the listed anchor. The final token and decoder execute at full depth. RepoBench-C uses the official v1.1 32K subset. Avg. is the unweighted seven-task mean.}
\label{tab:llama-single-map-quality}
\maintablefont
\setlength{\tabcolsep}{1.5pt}
\renewcommand{\arraystretch}{1}
\begin{tabularx}{\linewidth}{>{\raggedright\arraybackslash}p{86pt}*{8}{Y}}
\toprule
Method & NQA & QAS & MFQA & HQA & 2Wiki & MSQ & RBC & Avg. \\
\midrule
Native & 27.54 & 44.73 & 56.08 & 57.55 & 49.63 & 33.01 & 66.07 & 47.80 \\
MAP-$m_{12}$ & 18.33 & 27.52 & 37.71 & 32.57 & 15.84 & 11.33 & 51.22 & 27.79 \\
MAP-$m_{14}$ & 24.09 & 34.73 & 49.21 & 40.86 & 32.74 & 22.65 & 55.20 & 37.07 \\
MAP-$m_{16}$ & 26.79 & 39.76 & 51.02 & 52.17 & 39.32 & 28.96 & 61.01 & 42.72 \\
MAP-$m_{18}$ & 28.96 & 43.14 & 53.31 & 58.04 & 48.02 & 27.19 & 60.47 & 45.59 \\
MAP-$m_{20}$ & 31.28 & 42.42 & 55.22 & 57.65 & 46.88 & 32.24 & 61.72 & 46.77 \\
MAP-$m_{22}$ & 29.56 & 44.46 & 54.41 & 55.85 & 50.77 & 30.40 & 63.79 & 47.03 \\
MAP-$m_{24}$ & 29.88 & 44.07 & 54.21 & 55.99 & 47.67 & 31.61 & 64.58 & 46.86 \\
MAP-$m_{26}$ & 29.74 & 44.76 & 54.60 & 55.88 & 48.10 & 31.21 & 65.10 & 47.06 \\
\bottomrule
\end{tabularx}
\end{table}

\begin{table}[htbp]
\centering
\caption{Llama-3.1-8B-Instruct single-anchor TTFT speedup ($\times$) on the seven downstream tasks, corresponding to Table~\ref{tab:llama-single-map-quality}. Each task reports the ratio of three-repetition mean Native TTFT to method TTFT. Avg. is the unweighted arithmetic mean of the seven task speedups, not a pooled-latency speedup. The timing protocol follows Appendix~\ref{app:timing-protocol}.}
\label{tab:single-map-seven-task-speed}
\maintablefont
\setlength{\tabcolsep}{1.5pt}
\renewcommand{\arraystretch}{0.95}
\begin{tabularx}{\linewidth}{>{\raggedright\arraybackslash}p{86pt}*{8}{Y}}
\toprule
Method & NQA & QAS & MFQA & HQA & 2Wiki & MSQ & RBC & Avg. \\
\midrule
Native & 1.000 & 1.000 & 1.000 & 1.000 & 1.000 & 1.000 & 1.000 & 1.000 \\
MAP-$m_{12}$ & 2.190 & 1.923 & 1.975 & 2.066 & 1.979 & 2.091 & 2.144 & 2.053 \\
MAP-$m_{14}$ & 1.955 & 1.764 & 1.799 & 1.868 & 1.802 & 1.885 & 1.922 & 1.856 \\
MAP-$m_{16}$ & 1.769 & 1.625 & 1.655 & 1.702 & 1.656 & 1.716 & 1.743 & 1.695 \\
MAP-$m_{18}$ & 1.611 & 1.500 & 1.525 & 1.558 & 1.529 & 1.571 & 1.595 & 1.556 \\
MAP-$m_{20}$ & 1.483 & 1.405 & 1.422 & 1.446 & 1.420 & 1.452 & 1.469 & 1.442 \\
MAP-$m_{22}$ & 1.366 & 1.307 & 1.323 & 1.339 & 1.327 & 1.351 & 1.362 & 1.339 \\
MAP-$m_{24}$ & 1.275 & 1.235 & 1.244 & 1.257 & 1.244 & 1.261 & 1.269 & 1.255 \\
MAP-$m_{26}$ & 1.193 & 1.165 & 1.171 & 1.179 & 1.170 & 1.184 & 1.189 & 1.178 \\
\bottomrule
\end{tabularx}
\end{table}

\textbf{Routing-seed sensitivity.} Across seeds 42, 1234, and 3407, MR's seven-task means range from 43.80 to 44.05, all below ACSSP-B's 46.35 (Table~\ref{tab:additional-quality}). The MR mean is $43.91\pm0.13$, where $\pm$ denotes sample SD across seed-level averages. Each seed matches ACSSP-B's per-request aggressive counts, supporting a benefit from score-guided token selection across the tested random allocations. Averages use unrounded code scores. Table~\ref{tab:mr-seed-ttft} reports seed-level RULER timing means.

\begin{table}[htbp]
\centering
\caption{MR quality by routing seed. QA and RepoBench share the same frozen control configuration. Avg. equally weights the seven tasks. Its sample SD is computed across seed-level averages.}
\label{tab:additional-quality}
\maintablefont
\setlength{\tabcolsep}{1.5pt}
\renewcommand{\arraystretch}{1}
\begin{tabularx}{\linewidth}{>{\raggedright\arraybackslash}p{86pt}*{8}{Y}}
\toprule
Seed & NQA & QAS & MFQA & HQA & 2Wiki & MSQ & RBC & Avg. \\
\midrule
42 & 29.16 & 40.01 & 52.61 & 54.54 & 42.99 & 28.05 & 60.99 & 44.05 \\
1234 & 28.04 & 41.44 & 51.97 & 54.12 & 43.32 & 28.01 & 60.27 & 43.88 \\
3407 & 27.89 & 40.78 & 51.90 & 52.82 & 43.00 & 29.07 & 61.14 & 43.80 \\
\midrule
Mean & 28.36 & 40.74 & 52.16 & 53.83 & 43.10 & 28.38 & 60.80 & 43.91 \\
Sample SD & 0.69 & 0.72 & 0.39 & 0.90 & 0.19 & 0.60 & 0.47 & 0.13 \\
\midrule
\rowcolor{acssprow}
\method-B & 29.37 & 42.03 & 53.94 & 57.81 & 47.51 & 31.94 & 61.88 & 46.35 \\
\bottomrule
\end{tabularx}
\end{table}

\begin{table}[htbp]
\centering
\caption{MR TTFT by routing seed (ms). Each entry averages three timing repetitions of 20 requests. Mean and sample standard deviation summarize these seed-level means, rather than individual request or repetition variability.}
\label{tab:mr-seed-ttft}
\maintablefont
\setlength{\tabcolsep}{6pt}
\renewcommand{\arraystretch}{1}
\begin{tabularx}{\linewidth}{l*{4}{Y}}
\toprule
Seed & 2K & 8K & 32K & 128K \\
\midrule
42 & 93.95 & 385.17 & 2163.83 & 21416.91 \\
1234 & 94.09 & 385.33 & 2167.53 & 21430.23 \\
3407 & 96.86 & 395.84 & 2223.48 & 21939.78 \\
\midrule
Mean & 94.97 & 388.78 & 2184.95 & 21595.64 \\
Sample SD & 1.64 & 6.11 & 33.42 & 298.11 \\
\bottomrule
\end{tabularx}
\end{table}

MR RULER speedups use the shared Native reference from the MA/MC component-control measurements (3501.27 ms at 32K and 34541.31 ms at 128K), each averaged over three repetitions. We divide these reference means by MR's TTFT averaged over three repetitions and three routing seeds, yielding $1.602\times$ and $1.599\times$, respectively. These ratios use a shared baseline, not a separately paired Native run for each seed. RepoBench speedups are included in the downstream tables above.

\clearpage
\subsection{Prefill FLOPs and Component Breakdown}
\label{app:prefill-flops}

Table~\ref{tab:llama-prefill-flops} summarizes Llama-3.1-8B-Instruct prefill matrix-multiplication FLOPs on all 1,450 downstream requests. Native and POP counts use the actual prompt lengths. Each ACSSP profile uses measured token routes, including the original positions of conservative queries, rather than nominal acceptance fractions. We count one prompt prefill through the first-token LM-head logits, with one fused multiply-add counted as two FLOPs. Subsequent decoding, warmups, and repeated timing runs are excluded. Within each task, requests receive equal weight. Avg. equally weights the seven task means. Reduction is $100(1-\overline F_{\mathrm{method}}/\overline F_{\mathrm{Native}})$, not the average of task-wise percentage reductions.

\begin{table}[htbp]
\centering
\caption{Llama-3.1-8B-Instruct prefill matmul FLOPs (TFLOPs/request) and reduction relative to Native. (a) Task-level means and their unweighted average. (b) Additive operator breakdown of the same seven-task average. LR denotes the low-rank residual correction. Extra is the sum of FLOPs for base KV mapping, low-rank residual corrections, and extra verification QK divided by the method's total FLOPs, expressed as a percentage. Reduction includes mapping and verification matmuls. Entries are rounded independently.}
\label{tab:llama-prefill-flops}
\maintablefont
\setlength{\tabcolsep}{1.5pt}
\renewcommand{\arraystretch}{1.05}
\begin{tabularx}{\linewidth}{>{\raggedright\arraybackslash}p{50pt}*{9}{Y}}
\toprule
\multicolumn{10}{l}{\textbf{(a) Seven-task FLOPs and reduction}} \\
Method & NQA & QAS & MFQA & HQA & 2Wiki & MSQ & RBC & Avg. & \shortstack{Red.\\(\%)} \\
\midrule
Native & 519.741 & 80.160 & 113.127 & 227.180 & 117.288 & 283.318 & 416.013 & 250.975 & 0.00 \\
POP & 361.412 & 55.975 & 78.951 & 158.355 & 81.849 & 197.414 & 289.583 & 174.791 & 30.36 \\
\rowcolor{acssprow} \method-F & 287.253 & 44.945 & 63.375 & 126.793 & 65.683 & 158.076 & 230.337 & 139.495 & 44.42 \\
\rowcolor{acssprow} \method-B & 295.421 & 46.683 & 65.872 & 131.518 & 68.243 & 164.119 & 236.667 & 144.075 & 42.59 \\
\rowcolor{acssprow} \method-S & 338.452 & 53.527 & 75.179 & 150.103 & 77.745 & 187.178 & 271.646 & 164.833 & 34.32 \\
\midrule
\multicolumn{10}{l}{\textbf{(b) Operator breakdown of the seven-task average}} \\
Method & \shortstack{Native\\QKV+O} & \shortstack{Native\\MLP} & \shortstack{Attn.\\QK+AV} & \shortstack{Base\\KV map} & \shortstack{LR\\corr.} & \shortstack{Verif.\\QK} & \shortstack{LM\\head} & Total & \shortstack{Extra\\(\%)} \\
\midrule
Native & 35.825 & 150.465 & 64.685 & 0.000 & 0.000 & 0.000 & 0.001 & 250.975 & 0.00 \\
POP & 24.630 & 103.448 & 44.473 & 2.239 & 0.000 & 0.000 & 0.001 & 174.791 & 1.28 \\
\rowcolor{acssprow} \method-F & 19.372 & 81.364 & 34.966 & 3.514 & 0.275 & 0.002 & 0.001 & 139.495 & 2.72 \\
\rowcolor{acssprow} \method-B & 20.051 & 84.214 & 36.164 & 3.379 & 0.264 & 0.002 & 0.001 & 144.075 & 2.53 \\
\rowcolor{acssprow} \method-S & 23.079 & 96.932 & 41.583 & 2.997 & 0.234 & 0.007 & 0.001 & 164.833 & 1.96 \\
\bottomrule
\end{tabularx}
\end{table}

\textbf{Accounting boundary.} Native QKV+O and MLP include all executed token-layer projections, including native layers within the verification band and continuation. Attention QK+AV counts visible causal query-key pairs at the actual active query positions. Base KV mapping and low-rank residual correction costs include verification-band drafts for all eligible tokens, counted once and reused after routing. Verification QK counts both extra dense scoring passes in the fused implementation, including products before masking. It excludes native execution within the verification band already counted in the other columns. The final prompt token remains active through all layers. RMSNorm, RoPE, softmax, activations, scalar arithmetic and reductions, comparisons, indexing, data movement, kernel padding, and synchronization are outside this matmul-only count. Their runtime costs are not zero, so these reductions are neither hardware-instruction measurements nor latency predictions.

\textbf{Compute savings after overhead.} ACSSP-F, ACSSP-B, and ACSSP-S reduce mean matmul FLOPs by 44.42\%, 42.59\%, and 34.32\% relative to Native, compared with POP's 30.36\%. Relative to POP, the reductions are 20.2\%, 17.6\%, and 5.7\%, respectively, and every profile uses fewer FLOPs on each of the seven tasks. For ACSSP-B, mapping and verification matmuls account for 2.53\% of its total, while the largest absolute savings over POP come from native MLP and attention operations. Thus the measured routes retain a net arithmetic saving after their construction and verification overhead is included.

\subsection{Complete DASH and FastKV Comparisons}
\label{app:broader-baselines-full}

Table~\ref{tab:sota-tradeoff-full} provides the complete task-level results for the comparison in Section~\ref{sec:broader-baselines}. We report quality on all seven tasks and RULER TTFT speedup over Native at 32K.

\begin{table}[htbp]
\centering
\caption{Complete comparison with DASH and FastKV on Llama-3.1-8B-Instruct. Avg. is the seven-task mean quality; Speedup reports RULER TTFT speedup ($\times$) over Native.}
\label{tab:sota-tradeoff-full}
\maintablefont
\setlength{\tabcolsep}{1.5pt}
\renewcommand{\arraystretch}{0.95}
\begin{tabularx}{\linewidth}{>{\raggedright\arraybackslash}p{86pt}*{9}{Y}}
\toprule
Method & NQA & QAS & MFQA & HQA & 2Wiki & MSQ & RBC & Avg. & Speedup \\
\midrule
Native & 27.54 & 44.73 & 56.08 & 57.55 & 49.63 & 33.01 & 66.07 & 47.80 & 1.000 \\
FastKV & 28.11 & 39.90 & 55.25 & 54.96 & 46.72 & 31.01 & 66.62 & 46.08 & 1.656 \\
DASH ($\rho{=}1/3$) & 26.22 & 34.72 & 40.82 & 49.88 & 41.45 & 24.82 & 60.58 & 39.79 & 1.311 \\
DASH ($\rho{=}2/3$) & 20.51 & 28.56 & 28.71 & 41.87 & 35.80 & 21.31 & 55.21 & 33.14 & 1.793 \\
\rowcolor{acssprow}
\method-F & 27.94 & 42.53 & 53.80 & 56.92 & 46.49 & 26.86 & 60.09 & 44.95 & 1.678 \\
\rowcolor{acssprow}
\method-B & 29.37 & 42.03 & 53.94 & 57.81 & 47.51 & 31.94 & 61.88 & 46.35 & 1.660 \\
\rowcolor{acssprow}
\method-S & 29.80 & 44.12 & 53.06 & 56.73 & 49.49 & 31.20 & 63.48 & 46.84 & 1.469 \\
\bottomrule

\end{tabularx}
\end{table}

\clearpage
\microtypesetup{protrusion=false}
\section{Qualitative Examples of Improvements over POP}
\label{app:qualitative-examples}

We present three examples selected from the Llama-3.1-8B-Instruct evaluations in which \method-B improves on POP, including two from HotpotQA and one from RepoBench. Each compares Native, POP, and \method-B on the same request. Inputs are excerpted for readability, while evaluation uses the full processed prompts. Outputs are reproduced from the evaluation records, with RepoBench restricted to the extracted first line used for scoring. These cases illustrate specific output differences. Their selection does not support estimates of overall improvement frequency or claims about the internal routing mechanism.

\subsection{HotpotQA: Answering with the Requested Entity}
\label{app:qualitative-hotpotqa}

\textbf{Input length:} 14,036 tokens. \textbf{Sample ID:}\par\noindent
\path{e4df9576e5cd102024e81baf94a43325335d0ba2d8892041}.

\textbf{Input excerpts.} The following sentences are drawn from two passages in the original input, with intervening material omitted.
\begin{quote}

[\ldots]\par
``We Found Love'' is a song by Barbadian singer Rihanna from her sixth studio album, Talk That Talk (2011).
\par[\ldots]\par
The song debuted at number two on the UK Singles Chart, behind Rihanna's ``We Found Love''.
\par[\ldots]
\end{quote}
The second excerpt is from the passage describing The Wanted's ``Lightning.''

\textbf{Question.} The song that came out ahead of The Wanted's ``Lightning'' on the UK Singles Chart was featured on which album?

\begin{table}[htbp]
\centering
\caption{HotpotQA outputs for the album-identification example.}
\label{tab:qualitative-album}
\begin{tabularx}{\linewidth}{lX}
\toprule
Source & Answer \\
\midrule
Reference & Talk That Talk \\
Native & Talk That Talk \\
POP & Rihanna's ``We Found Love'' \\
\rowcolor{acssprow}
\method-B & Talk That Talk \\
\bottomrule
\end{tabularx}
\end{table}

\textbf{Observation.} The question requires linking a chart position to a song and then to its album. POP returns the song, whereas Native and \method-B return the requested album and match the reference answer.

\clearpage
\subsection{RepoBench: Completing the Evaluator Return}
\label{app:qualitative-repobench}

\textbf{Input length:} 23,563 tokens. \textbf{Setting:} Python, cross-file-first. \textbf{Sample ID:}\par\noindent
\path{python-cross_file_first-001-ab3cd10a5686}.

The target file is \path{tools/train_net.py} in the benchmark repository \path{u2seg/U2Seg}. All three methods receive the same processed prompt.

\textbf{Input excerpt.} The function builds a list of dataset evaluators. The visible branches handle empty and single-element lists. Earlier repository context and function statements are omitted. Long code statements are wrapped for display only. The POP output below is a single extracted line in the evaluation record.

\begin{verbatim}
    # ... preceding input omitted ...
    if len(evaluator_list) == 0:
        raise NotImplementedError(
            "no Evaluator for the dataset {} with the type {}"
            .format(
                dataset_name, evaluator_type)
        )
    elif len(evaluator_list) == 1:
        return evaluator_list[0]
\end{verbatim}

\textbf{Reference next line:}
\begin{verbatim}
    return DatasetEvaluators(evaluator_list)
\end{verbatim}

\textbf{Native:}
\begin{verbatim}
    return DatasetEvaluators(evaluator_list)
\end{verbatim}

\textbf{POP:}
\begin{verbatim}
    if comm.is_this_rank_for_precisebn(
        cfg, len(comm.get_world_size())):
\end{verbatim}

\textbf{\method-B:}
\begin{verbatim}
    return DatasetEvaluators(evaluator_list)
\end{verbatim}

\textbf{Observation.} Native and \method-B exactly match the reference next line, which returns the combined evaluators. POP introduces an additional condition instead. The difference is substantive rather than purely typographic, but matching the reference line does not establish execution-based correctness.

\clearpage
\subsection{HotpotQA: Comparing Species Counts}
\label{app:qualitative-hotpotqa-counts}

\textbf{Input length:} 9,732 tokens. \textbf{Sample ID:}\par\noindent
\path{7e525340152c2f4b26d7fba85c680dde7b75af77356a7c22}.

\textbf{Input excerpts.} The following excerpts retain the species counts from the two relevant passages.
\begin{quote}
[\ldots]\par
Pistacia is a genus of flowering plants in the cashew family, Anacardiaceae. It contains 10 to 20 species [\ldots]
\par[\ldots]\par
The orchid genus Dracula, abbreviated as Drac in horticultural trade, consists of 118 species native to Mexico, Central America, Colombia, Ecuador and Peru.
\par[\ldots]
\end{quote}

\textbf{Question.} Whiich genus has more species, Dracula or Pistacia?
The spelling of the question is retained from the input.

\begin{table}[htbp]
\centering
\caption{HotpotQA outputs for the species-count comparison.}
\label{tab:qualitative-counts}
\begin{tabularx}{\linewidth}{lX}
\toprule
Source & Answer \\
\midrule
Reference & Dracula \\
Native & Dracula \\
POP & Pistacia \\
\rowcolor{acssprow}
\method-B & Dracula \\
\bottomrule
\end{tabularx}
\end{table}

\textbf{Observation.} The passages give 118 species for Dracula and 10-20 for Pistacia. Native and \method-B select the genus with the larger count, whereas POP selects the other genus.

\end{document}